\documentclass[10pt,twocolumn,letterpaper]{article}

\usepackage[pagenumbers]{cvpr} %

\usepackage[dvipsnames]{xcolor}

\colorlet{lightred}{red!50}

\usepackage{colortbl}

\newcommand{\coolname}{MapSplat\xspace}

\newcommand{\absrel}{\textrm{rel}}
\newcommand{\threshI}{\tau}

\colorlet{tabfirst}{Green!25}
\definecolor{tabsecond}{rgb}{1, 0.96, 0.7}
\definecolor{tabthird}{rgb}{1, 0.85, 0.7}

\definecolor{cvprblue}{rgb}{0.21,0.49,0.74}
\usepackage[pagebackref,breaklinks,colorlinks,citecolor=cvprblue]{hyperref}

\def\paperID{446} %
\def\confName{3DV\xspace}
\def\confYear{2027\xspace}

\title{\coolname: Feed-Forward Geometry Beyond Visible Surfaces}

\author{\fontsize{10.95}{13.6}\selectfont Mehar Khurana$^{1}$\hspace{0.7em}Nikhil Keetha$^{1}$\hspace{0.7em}Khiem Vuong$^{1}$\hspace{0.7em}Marcel Schreiber$^{2}$\hspace{0.7em}Tarasha Khurana$^{1*}$\hspace{0.7em}Deva Ramanan$^{1}$\\
\fontsize{10.95}{13.6}\selectfont $^{1}$Carnegie Mellon University \qquad $^{2}$Robert Bosch GmbH, Corporate Research\\[-14pt]
\raisebox{-11.5pt}[0pt][0pt]{\footnotesize $^{*}$Work done while at Carnegie Mellon University}
}

\begin{document}
\maketitle
\begin{abstract}
Multi-view feed-forward networks have revolutionized the field of geometric reconstruction, typically by predicting depth (or point) maps and cameras for each of $N$ input views. 
These methods are inherently 2.5D in that they are trained to predict only visible surfaces in each input view, with no signal to infer occluded geometry.
We introduce \coolname, an approach for extending feed-forward geometry engines to predict partially-occluded surfaces, or ``2.6D" reconstructions. 
Our key insight is that instead of supervising individual 3D point predictions, we can instead predict 3D (Gaussian) primitives that can be differentiably rendered into depth maps and supervised with depth map losses beyond the visible extent. 
Because our 3D primitives are no longer individually supervised via a 1:1 mapping, they can potentially learn to model occluded geometry. To encourage this behavior, we train our models with rendering losses across $N$ input views and $K$ additional nearby views. 
From this perspective, differentiable rendering can be seen as a mechanism for ``cheaply" scaling multi-view geometry predictions from $N$ views into as if it were $N+K$ inputs. 
In practice, we train \coolname by adding a lightweight Gaussian prediction head to an existing $N$-view geometry predictor (MapAnything) and efficiently applying $N+K$ depth rendering losses via splatting.
While only requiring a small-scale training on ScanNet++V2, \coolname reduces depth error in novel regions by 61\% relative to its MapAnything backbone when evaluated on ScanNet++V2, ETH3D, and TartanAirV2.
\end{abstract}

\vspace{-1em}
\section{Introduction}
\label{sec:intro}

\newlength{\figonewidth}\setlength{\figonewidth}{\linewidth}
\begin{figure}[tb]
\centering
\begin{subfigure}{\figonewidth}
\centering
\includegraphics[width=\linewidth]{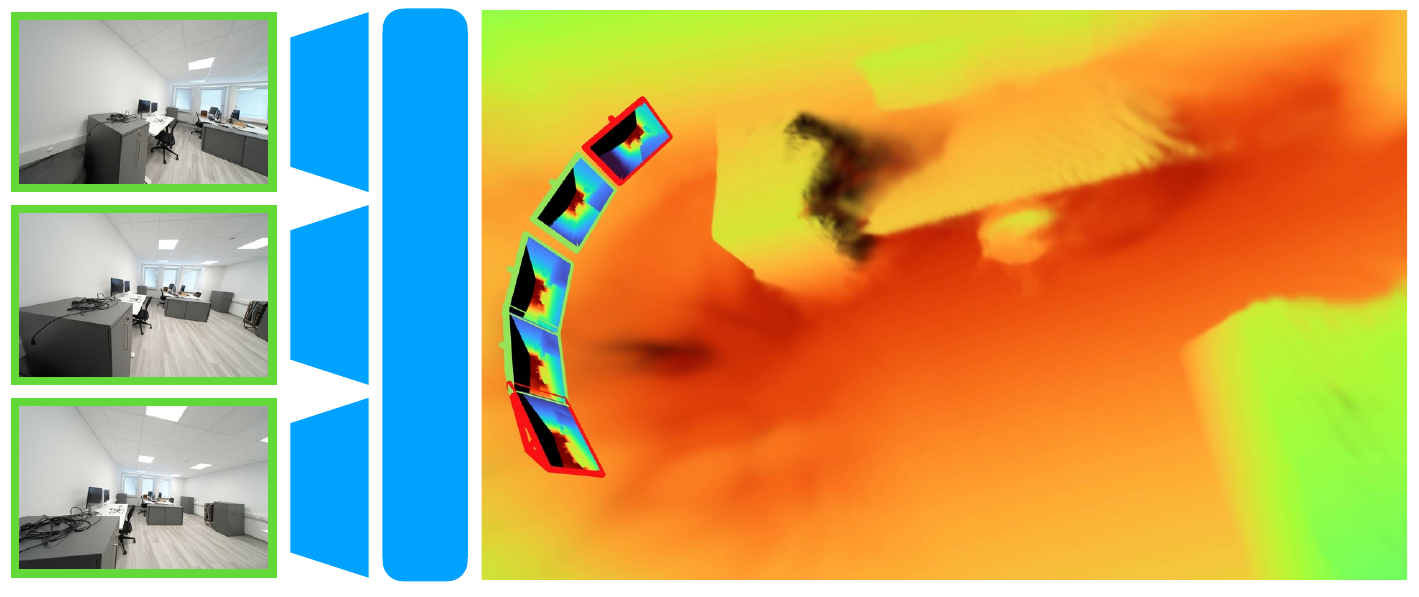}
\caption{}
\label{fig:teaser_a}
\end{subfigure}

\vspace{2pt}

\begin{subfigure}{0.883\figonewidth}
\centering
\includegraphics[width=\linewidth]{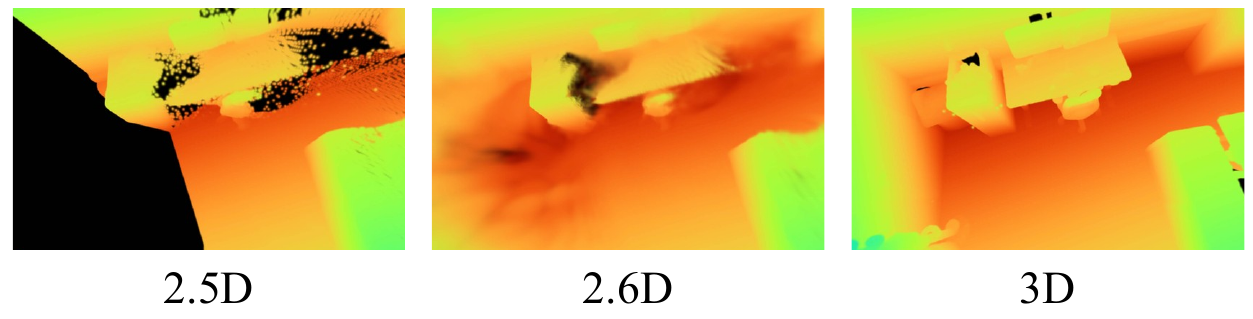}
\caption{}
\label{fig:teaser_b}
\end{subfigure}
\caption{\label{fig:teaser}%
\textbf{\coolname is a lightweight modification of existing feed-forward multi-view transformers to predict geometric 3D Gaussian primitives beyond visible surfaces.}
({\bf a}) Given $N=3$ \textcolor{OliveGreen}{input unposed images}, rather than supervising each 3D point via a 1:1 mapping, \coolname splats the primitives onto both \textcolor{OliveGreen}{N input cameras} and \textcolor{lightred}{K novel cameras} to render depth maps that model both visible and occluded surfaces, which are then supervised by comparing to ground-truth depth maps.
In practice, \coolname can be trained with the same multi-view training datasets used to train feedforward predictors and requires only extending pointmap (xyz) heads to predict Gaussian covariances and opacity (see \cref{fig:method}).
({\bf b}) \coolname extends predictors that predict only visible (2.5D) surfaces to also model parts of the scene not visible in the $N$ input views (``2.6D''), approaching a full 3D model as more $K$ novel views are supervised during training.
Note that this additional 3D understanding comes ``for free'', as test-time inference is nearly identical to the original $N$-view multi-view transformer. 
}
\end{figure}

Multi-view geometry has been traditionally addressed via multistage pipelines built on feature matching and bundle adjustment optimization. In recent years, it has been revolutionized through data-driven learning, via feed-forward geometry models such as VGGT~\cite{wang2004image}, DepthAnything3~\cite{lin2025depthanything3} or MapAnything~\cite{keetha2024splatam} that predict pointmaps and cameras in a single forward pass. %
However, such models predict only the surfaces that are visible in their input views: they are fundamentally 2.5D, failing to produce a full 3D reconstruction that includes hidden surfaces.

Our key insight for addressing this gap is as follows: {\em we repurpose novel-view supervision from the novel-view synthesis literature for 3D geometry prediction of hidden surfaces.} Specifically, we present \textbf{\coolname}, a simple framework for adding a lightweight Gaussian head to frozen feed-forward geometry backbones%
, extending XYZ pointmap outputs to also predict Gaussian covariances and opacity, but notably, {\em not} RGB, as our focus is 3D geometry understanding. Instead of directly supervising per-pixel depth (as our backbones do), we differentiably render (or splat~\cite{kerbl20233d, keetha2024splatam}) 3D Gaussians into depth maps and supervise against ground-truth depth. Crucially, we render depth for the $N$ input cameras \emph{and} $K$ additional held-out cameras (Fig.~\ref{fig:teaser}).
The $K$ held-out views expose training geometry hidden in the $N$ views, and their depth loss drives the feed-forward model to predict geometry beyond the directly visible 2.5D surfaces.
We call the result ``2.6D'' geometry; as $K$ grows, the reconstruction approaches a full 3D model.
Hence, differentiable rendering loss on novel view depthmaps can be seen as a ``cheap" mechanism for extending feedforward predictors beyond visible geometry, using the same datasets and near-identical test-time inference.

{\bf Do feed-forward Gaussian splats already capture hidden geometry?} Our approach of building Gaussian heads on top of feedforward geometry backbones is well-explored by the literature on large Gaussian reconstruction models ~\cite{jiang2025anysplat, an2025c3g, ye2025yonosplat, veicht2026zipsplat}. We extensively compare to such approaches in our experiments, but find that such models are rather poor geometry predictors, producing rendered depth maps that are surprisingly even worse than the backbone on which they are built (Table~\ref{tab:covis_split}). We posit that it is difficult to post-train geometric backbones for both RGB and depth, leading to geometric forgetting. %
We find that training lightweight heads with geometry-only losses is enough to prevent forgetting while allowing the model to learn to decode hidden geometry. However, to do so, we avoid making large architectural changes (such as learnable queries for capturing hidden geometry) and instead find that novel-view depthmap supervision suffices.

\noindent In summary, we make the following contributions:
\begin{enumerate}
    \item \textbf{2.6D geometry via splatting.}
    We augment feed-forward geometry transformers with a Gaussian head and replace per-view depth supervision with novel-view depth rendering supervision, extending 2.5D predictors along a continuum toward full 3D controlled by the number of held-out views $K$ used for training supervision.

    \item \textbf{Scalable multi-view supervision.}
    Splatting-based rasterization scales multi-view training from $N$ to $N{+}K$ views cheaply, using the same training datasets and adding near-zero test-time cost.

    \item \textbf{Showing supervision signal alone changes prediction behavior.}
    We show that switching from per-pixel depth loss to rendering-based supervision is sufficient to shift predictions from pixel-aligned to non-pixel-aligned, even atop a frozen backbone with strong pixel-aligned priors and without any architectural changes.
    The 2.5D limitation of prior work stems from the training objective, not the network design.
\end{enumerate}
\noindent Overall, despite only training at small scale on ScanNet++V2~\cite{yeshwanth2023scannet++}, \coolname either maintains or improves upon the performance of the base model on visible surfaces, and outperforms state-of-the-art in unseen regions. %
Code and models will be open-sourced.

\section{Related Work}
\label{sec:related}

\paragraph{Feed-forward geometry models.}
Monocular depth estimators~\cite{piccinelli2024unidepth, li2018megadepth, bhat2023zoedepth, yang2024depth} laid the groundwork for modern feed-forward 3D reconstruction by learning to regress geometry from single images.
Building on these single-view foundations, DUSt3R~\cite{wang2024dust3r} and MASt3R~\cite{mast3r} extended feed-forward prediction to the multi-view setting, predicting dense 3D pointmaps and relative poses from unposed image pairs without explicit camera priors.
Subsequent works extend this paradigm to more than two views~\cite{tang2025mv, yang2025fast3r, wang2025vggt}, adopt multi-task objectives that jointly predict cameras, correspondences, depth, and pointmaps~\cite{wang2025vggt, lin2025depthanything3, wang2025pi, keetha2025mapanything}, and specialize the framework for downstream tasks such as SLAM~\cite{murai2025mast3r, liu2025slam3r}, sparse-view SfM~\cite{duisterhof2025mast3r}, and dynamic reconstruction~\cite{han2025d, karhade2025any4d}.
However, all of these methods supervise per-view depth or pointmap predictions against visible surfaces only, operating in a ``2.5D'' regime with no learning signal for occluded geometry.
\coolname addresses this limitation by predicting 3D Gaussian primitives and rendering them onto novel views for depth supervision, enabling geometry supervision beyond the directly visible surfaces.

\vspace{-1em}

\begin{figure}[tb]
\centering
\begin{subfigure}{\linewidth}
\centering
\includegraphics[width=\linewidth]{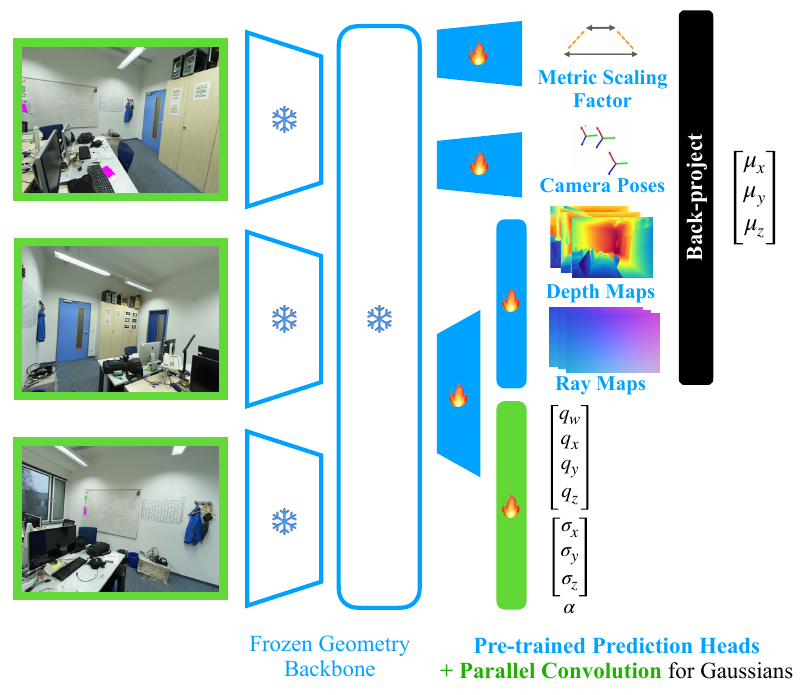}
\caption{}
\label{fig:method_a}
\end{subfigure}

\vspace{4pt}

\begin{subfigure}{\linewidth}
\centering
\includegraphics[width=\linewidth]{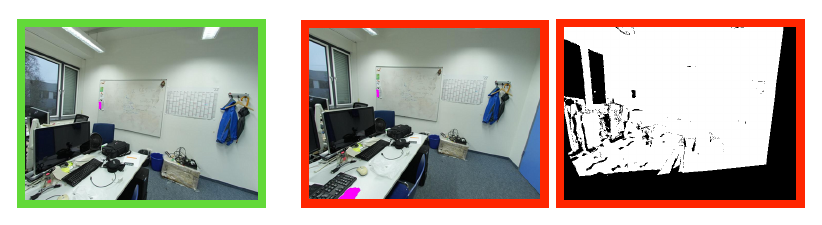}
\caption{}
\label{fig:method_b}
\end{subfigure}
\caption{\label{fig:method}%
\textbf{While \coolname extends an existing feed-forward geometry predictor~\cite{keetha2025mapanything} for 3D Gaussian prediction in a lightweight and standard way (a), its key insight for enabling beyond visible surface prediction lies in the supervision scheme (b).}
 ({\bf a}) 
 We augment dense (XYZ) heads to also predict Gaussian covariances (represented as scales and a quaternion rotation) and opacity $\alpha$. In practice, we find that we can train such additional outputs by freezing the transformer backbone and adapting only the head. ({\bf b}) \coolname can be trained with the same multi-view training data used to train $N$-view feedforward predictors, where crucially, the depth rendering loss is augmented with $K$ novel-views having high co-visibility; specifically, where 80\% of the pixels in the \textcolor{lightred}{novel views} are visible in the \textcolor{OliveGreen}{input views}.
}
\end{figure}

\paragraph{Feed-forward Gaussian splatting.}
A parallel line of research leverages 3D Gaussian Splatting~\cite{kerbl20233d} as a differentiable representation for feed-forward reconstruction.
Large reconstruction models~\cite{lrm, gslrm, xu2024grm} first demonstrated that transformers can predict Gaussian parameters from images in a single pass.
Follow-up works improve geometric accuracy through epipolar cost volumes~\cite{chen2024mvsplat, wang2024freesplat, wang2025freesplat++, xu2024depthsplat} or cross-view weight sharing~\cite{smart2024splatt3r}, and extend the framework to 360$^\circ$ scenes~\cite{chen2024mvsplat360}, long sequences~\cite{ziwen2024long}, and pose-free settings~\cite{wang2023pf, hong2024pf3plat, chen2024pref3r, xu2025siu3r}.
Most approaches predict per-pixel Gaussians~\cite{charatan2024pixelsplat, ye2025yonosplat, gupta2026genwildsplat, zhang2025transplat, hosseinzadeh2025g3splat}, while others reduce redundancy through voxelization~\cite{jiang2025anysplat, wang2025volsplat, miao2025evolsplat}, downsampling~\cite{xu2025resplat} or learnable query tokens~\cite{an2025c3g, chennova3r, zhang2024gaussian, wang2026tttlrm}.
While these methods differ in architecture and output representation, a more fundamental distinction lies in their supervision strategy.
Most supervise with RGB losses (and occasionally depth losses) on the input views only~\cite{charatan2024pixelsplat, chen2024mvsplat, ye2025yonosplat, jiang2025anysplat, xu2024depthsplat}.
More recently, C3G~\cite{an2025c3g} renders Gaussians to held-out novel views, but supervises with photometric (RGB) loss, optimizing for appearance fidelity rather than geometric accuracy.
Lastly, one concurrent work, ZipSplat \cite{veicht2026zipsplat}, also supervises Gaussians with novel-view depth loss, but introduces a novel decoder that requires extensive training.
On the other hand, without any large architectural changes to existing feed-forward geometry predictors, we find that novel-view depthmap supervision suffices for enabling geometry prediction beyond the visible surface.

\vspace{-1em}

\paragraph{Complete and non-pixel-aligned 3D reconstruction.}
Pixel-aligned predictions inherently produce incomplete geometry: each view recovers only visible surfaces, and overlapping views generate redundant points for the same regions.
Several recent methods address this by abandoning pixel alignment entirely in favor of scene-level representations~\cite{li2025lari, xiang2025structured, duisterhof2025rayst3r, wu2025amodal3r, chang20243d, li2025triposg, chennova3r, an2025c3g, guedon2026surflo, tokengs2026, mescheder2026sharp, veicht2026zipsplat}.
Most notably, NOVA3R~\cite{chennova3r} introduces learnable scene tokens processed by a diffusion-based 3D autoencoder with a flow-matching decoder to predict non-pixel-aligned complete point clouds within the input-view frustum.
C3G~\cite{an2025c3g} takes a different approach, using learnable query tokens that attend across multi-view features in a transformer decoder to produce a compact set of 2K non-pixel-aligned Gaussians, learning scene decomposition purely from photometric supervision.
ZipSplat follows a similar recipe, where K-means is used as a knob to control the compaction of the scene tokens.
All these methods achieve more complete 3D representations, but at the cost of fundamentally different architectures: NOVA3R requires a new encoder structure and generative (flow-matching) training, while ZipSplat \& C3G replace the standard pointmap decoder with a query-based transformer.
\coolname demonstrates that such architectural overhauls are not necessary.
The strong geometric priors already learned by discriminative, supervised feed-forward models like MapAnything provide a rich starting point: a standard lightweight Gaussian head with novel-view depth supervision is sufficient to approach modeling geometry beyond visible surfaces.
The key is changing the \emph{supervision signal}, not rebuilding the architecture.

\vspace{-0.25em}

\section{\coolname}
\label{sec:method}

Given $N$ images $\{I_i\}_{i=1}^N$ of a scene, \coolname predicts a set of 3D Gaussian primitives in the coordinate frame of the first input view:
\begin{equation}
\label{eq:magsplat}
f_{\coolname}\!\left(\{I_i\}_{i=1}^N\right) = \mathcal{G} = \left\{(\boldsymbol{\mu}_j,\, \boldsymbol{\sigma}_j,\, \mathbf{q}_j,\, \alpha_j)\right\}_{j=1}^{N \cdot H \cdot W},
\end{equation}
where each Gaussian is parameterized by a center $\boldsymbol{\mu}_j \in \mathbb{R}^3$, anisotropic scale $\boldsymbol{\sigma}_j \in \mathbb{R}^3$, rotation quaternion $\mathbf{q}_j \in \mathbb{S}^3$, and opacity $\alpha_j \in [0,1)$.
The approach is applicable to any feed-forward visual geometry model that predicts per-view depth or pointmaps: we extend its dense prediction heads to also output Gaussian covariances and opacity, then replace per-view depth supervision with novel-view depth rendering supervision.
At training time, we render the predicted Gaussians into depth maps at the $N$ input views and $K$ additional held-out views with ground-truth camera poses, providing a learning signal for geometry beyond the directly visible surfaces.
The Gaussian centers are initialized from the backbone's per-pixel depth predictions, but because the loss operates on rendered depth rather than on individual Gaussian positions, they are free to shift off the visible surface during training.
The spatial extent of this 2.6D completion is guided by the covisibility structure of the training views: as $K$ grows, the Gaussians approach a full 3D model.
\cref{fig:method} illustrates the architecture and training.

{\bf Coordinate frames.} One important issue with $N$-view geometry predictors is the coordinate frame with which they predict; many approaches predict points in a world coordinate system aligned with the first input image camera and work with scale-normalized coordinates~\cite{wang2024dust3r,wang2025vggt}. From \coolname's perspective, it needs only training data where XYZ points and cameras are provided in the same coordinate system. In practice, we simply use the coordinate system of the base $N$-view model, which in the our case~\cite{keetha2025mapanything} is metric scale centered at the first input image camera.

{\bf Why not render Gaussians with predicted cameras?} An alternate design choice would have been to render from predicted cameras rather than ground truth. First, we point out that the underlying $N$-view model may not explicitly predict cameras~\cite{wang2024dust3r}, even though \coolname as a generic framework would still apply. That said, our base model of MapAnything {\em does} predict cameras since it predicts XYZ points via a composition of geometric factors including raymaps, depthmaps, and camera poses, and a metric scale factor. This means that Gaussians in \coolname are now predicted via such geometric factors as well. From this perspective, our depth error loss implicitly supervises all such factors. However, since individual factors like the predicted camera are not directly supervised (which might sacrifice capacity for our target objective of 2.6D), we found better results by rendering Gaussians from ground-truth cameras.
This can be seen as a form of {\em teacher forcing}; if the predictor were to produce perfect camera predictions, there would be no difference between using ideal versus predicted cameras during training, but in practice, training is sped up by using ideal cameras.

\subsection{Architecture}

\paragraph{Backbone.}

We instantiate \coolname on top of MapAnything~\cite{keetha2025mapanything}, though the approach applies to any feed-forward geometry model (e.g., DUSt3R~\cite{wang2024dust3r}, VGGT~\cite{wang2025vggt}).
MapAnything encodes each input image with a DINOv2 ViT-G encoder~\cite{oquab2023dinov2}, propagates information across views with an alternating-attention transformer, and decodes per-view tokens into per-pixel ray directions, depth, relative camera poses, and a metric scale factor.
In \coolname, the encoder and alternating-attention transformer are kept frozen throughout training, preserving their generalizable geometry priors.
The dense head, pose head, and scale head are fine-tuned jointly with the new Gaussian prediction head.

\vspace{-1em}

\paragraph{Gaussian prediction head.}

We augment the backbone's dense DPT decoder~\cite{ranftl2021vision} with a parallel convolutional branch that predicts Gaussian attributes.
The existing branch predicts per-pixel depth $d_i$ and ray directions $\hat{\mathbf{r}}_i$; combined with the predicted camera poses $(\mathbf{O}_i, \tilde{\mathbf{T}}_i)$ and metric scale $m$. 
We initialize Gaussian centers in the first view's coordinate frame by unprojection:
$\boldsymbol{\mu}_i = m \left(\mathbf{O}_i \cdot d_i\,\hat{\mathbf{r}}_i + \tilde{\mathbf{T}}_i\right)$,
where $\mathbf{O}_i$ is the rotation matrix derived from the predicted quaternion and $\tilde{\mathbf{T}}_i$ is the up-to-scale translation.
The new branch, trained from scratch while sharing intermediate DPT features, predicts the remaining Gaussian attributes $(\boldsymbol{\sigma}_i, \mathbf{q}_i, \alpha_i)$.
Scale is parameterized as $\boldsymbol{\sigma}_i = 10^{-3}\cdot\mathrm{softplus}(\mathbf{s}_i)\cdot d_i$ where \(s_i\) is the predicted scale factor and \(d_i\) is the depth along the corresponding ray. $\boldsymbol{\sigma}_i$ is clamped to $0.3$ to prevent degenerate primitives.
Opacity is derived from a predicted density $\rho_i = \sigma(x_i)$ via a CDF-style mapping~\cite{jiang2025anysplat}.
Rotation quaternions are L2-normalized: $\mathbf{q}_i = \hat{\mathbf{q}}_i\,/\,(\|\hat{\mathbf{q}}_i\| + \epsilon)$.
Because the loss operates on rendered depth rather than on individual Gaussian positions, jointly fine-tuning all prediction heads allows the Gaussians to learn anisotropic shapes and move off the visible surface, enabling 2.6D geometry completion.

\subsection{Training}

\paragraph{Depth rendering.}

Given the predicted Gaussians $\mathcal{G}$ in the first-view coordinate frame and a target camera with known pose $P_t$, we render a depth map via alpha compositing~\cite{kerbl20233d}:
\begin{equation}
\label{eq:rendering}
\hat{D}_t(\mathbf{p}) = \sum_{j=1}^{M} d_j \, \alpha_j \, G_j^{\text{2D}}(\mathbf{p}) \prod_{k=1}^{j-1} \left(1 - \alpha_k \, G_k^{\text{2D}}(\mathbf{p})\right),
\end{equation}
where $d_j$ is the depth of Gaussian $j$ in camera $t$, $G_j^{\text{2D}}$ is the 2D splatted Gaussian, and the sum runs over the $M$ Gaussians that overlap pixel $\mathbf{p}$ in depth order.
We render depth maps at all $N + K$ target views using gsplat~\cite{ye2025gsplat}.

\vspace{-1em}

\paragraph{Loss.}

\coolname is trained with a log-space depth loss applied to the rendered depth maps at all $N + K$ views:
\begin{equation}
\label{eq:loss}
\begin{split}
\mathcal{L}_{\text{depth}} = \sum_{t=1}^{N+K}
\left\| f_{\log}\!\left(\hat{D}_t\right)
- f_{\log}\!\left(D_t^{\text{GT}}\right) \right\|, \\
\text{where} \quad
f_{\log}(\mathbf{x})
= \frac{\mathbf{x}}{\|\mathbf{x}\|}
\log(1 + \|\mathbf{x}\|).
\end{split}
\end{equation}
Additionally, we use a multi-scale gradient matching loss $\mathcal{L}_{GM}$ \cite{ranftl2020towards, yang2024depth} to capture finer details. No direct per-pixel depth regression loss is applied to the Gaussians; all geometry learning proceeds through the rendering objective.
The loss at the $N$ input views drives accurate reconstruction of visible surfaces, while the loss at the $K$ held-out views provides a training signal for partially occluded geometry.

\vspace{-1em}

\paragraph{Covisibility-based view sampling.}

For each training example, we sample $N + K = 8$ views forming a connected covisibility graph~\cite{zhang2025ufm, keetha2025mapanything}.
Novel views are selected so that at least 80\% of their pixels are visible in at least one input view, ensuring the held-out cameras provide supervision for geometry just beyond the visible surface without requiring the model to hallucinate entirely unseen regions, which would not be possible without generative modeling.

\vspace{-1em}

\paragraph{Dataset.}

We train on ScanNet++V2~\cite{yeshwanth2023scannet++}, which provides dense ground-truth depth for indoor scenes obtained using high-fidelity laser scanners.
Despite this small-scale, single-dataset training, \coolname generalizes across indoor, outdoor, and synthetic benchmarks (see~\cref{sec:experiments}).

\vspace{-1em}

\paragraph{Implementation details.}

We use AdamW~\cite{loshchilov2017decoupled} and train for 10K iterations on 4 A6000 48GB GPUs with a batch size of 8.
Following MapAnything~\cite{keetha2025mapanything}, we employ a linear warmup to the peak learning rate for 10\% of the training duration and subsequently use a half-cycle cosine decay.
The convolutional branch from the DPT for Gaussian prediction uses a peak learning rate of $5\times10^{-5}$, while the existing MapAnything heads (DPT, pose, scale) are fine-tuned with a peak of $10^{-6}$.
The encoder and alternating-attention transformer remain frozen.
Training uses $N=4$ context views and $K=4$ held-out novel views; depth at all $N+K$ target viewpoints is rendered differentiably via gsplat~\cite{ye2025gsplat} and supervised against ground-truth depth.
As in MapAnything~\cite{keetha2025mapanything}, the norm in Eq.~\eqref{eq:loss} is a robust loss (shape $0.5$) on depth normalized by its mean; we use scale $0.25$ and weight $\mathcal{L}_{GM}$ by $0.04$.
All geometry learning proceeds through the depth rendering objective, with no direct regression loss on the Gaussian parameters.

\vspace{-0.25em}

\section{Experiments}
\label{sec:experiments}

\coolname predicts geometry that extends beyond visible surfaces; this section evaluates whether the predicted 2.6D geometry is accurate at both input and novel viewpoints.
Beyond depth improvements, \coolname also motivates a cleaner evaluation protocol for novel-view geometry.
Standard novel-view evaluation re-runs the model with the target image to estimate novel-view poses, conflating pose quality with geometry quality.
We instead adopt a single-pass metric protocol that fixes ground-truth poses and metric scale at test time, providing a deployment-realistic measure of predicted 3D geometry (see Evaluation Protocol below).

\begin{table*}[t]
\caption{\label{tab:covis_split}%
  \textbf{MapSplat improves geometry prediction quality over the backbone for both visible and non-visible surfaces across 3 benchmark datasets.}
  Given N = 4 input views, we report $\absrel\downarrow$ and $\threshI\,\%\uparrow$ on $K=4$ held-out novel views (median scale alignment),
  split into \emph{covisible} pixels (whose surface is visible in at least one input view) and
  \emph{non-covisible} pixels (visible in none).
    A surprising result we find is that feedforward Gaussian predictors built on top of geometry backbones often produce worse depth maps than those backbones - e.g., AnySplat/YonoSplat/ZipSplat underperform their VGGT/Pi3/DepthAnything3 backbones, particularly for visible pixels. This suggests that naively adding Gaussian heads can hurt geometry, particularly when optimized with RGB rendering losses. \coolname is trained on frozen features with depth-only losses, producing improved depthmaps over its MapAnything backbone. The improvement is most pronounced
  on non-covisible pixels, where \coolname reduces average $\absrel$ by 61\% relative
  (0.37 vs.\ 0.95) and improves $\threshI$ by 25$\times$ (22.5\% vs.\ 0.9\%) over its backbone. %
  Best per column in \colorbox{tabfirst}{\textbf{green}}, second \colorbox{tabsecond}{yellow},
  third \colorbox{tabthird}{orange}. * indicates that the method uses N = 2.}
\centering
\scriptsize
\setlength\tabcolsep{2pt}
\resizebox{\textwidth}{!}{%
\begin{tabular}{l@{\hspace{6pt}}c@{\hspace{8pt}}%
  cc@{\hspace{4pt}}cc@{\hspace{4pt}}cc@{\hspace{4pt}}cc@{\hspace{10pt}}%
  cc@{\hspace{4pt}}cc@{\hspace{4pt}}cc@{\hspace{4pt}}cc}
\toprule
& & \multicolumn{8}{c@{\hspace{10pt}}}{\textbf{Covisible Pixels}}
& \multicolumn{8}{c}{\textbf{Non-Covisible Pixels}} \\
\cmidrule(r{10pt}){3-10}\cmidrule{11-18}
& & \multicolumn{2}{c@{\hspace{4pt}}}{\textbf{Avg}}
& \multicolumn{2}{c@{\hspace{4pt}}}{\textbf{ScanNet++V2}}
& \multicolumn{2}{c@{\hspace{4pt}}}{\textbf{TartanAirV2}}
& \multicolumn{2}{c@{\hspace{10pt}}}{\textbf{ETH3D}}
& \multicolumn{2}{c@{\hspace{4pt}}}{\textbf{Avg}}
& \multicolumn{2}{c@{\hspace{4pt}}}{\textbf{ScanNet++V2}}
& \multicolumn{2}{c@{\hspace{4pt}}}{\textbf{TartanAirV2}}
& \multicolumn{2}{c}{\textbf{ETH3D}} \\
\textbf{Method} & \textbf{\#G}
& $\absrel\downarrow$ & $\threshI\uparrow$ & $\absrel\downarrow$ & $\threshI\uparrow$ & $\absrel\downarrow$ & $\threshI\uparrow$ & $\absrel\downarrow$ & $\threshI\uparrow$ & $\absrel\downarrow$ & $\threshI\uparrow$ & $\absrel\downarrow$ & $\threshI\uparrow$ & $\absrel\downarrow$ & $\threshI\uparrow$ & $\absrel\downarrow$ & $\threshI\uparrow$ \\
\midrule
\multicolumn{18}{l}{\textbf{Geometry / Depth / Point Predictors}}\\
VGGT~\cite{wang2025vggt} & 822K &
\cellcolor{tabthird}0.19 & \cellcolor{tabthird}32.8 &
\cellcolor{tabthird}0.19 & \cellcolor{tabthird}36.9 &
\cellcolor{tabthird}0.24 & \cellcolor{tabthird}19.5 &
\cellcolor{tabsecond}0.13 & \cellcolor{tabfirst}\textbf{42.0} &
0.97 & 1.0 &
0.99 & 0.7 &
0.98 & 0.5 &
0.94 & 1.8 \\
DepthAnything\,3~\cite{lin2025depthanything3} & 822K &
0.47 & 12.2 &
0.33 & 15.7 &
0.57 & 3.8 &
0.53 & 17.2 &
0.88 & 2.0 &
0.85 & 3.3 &
0.92 & 0.4 &
0.88 & 2.1 \\
DepthAnything\,3 (nested) & 822K &
0.50 & 12.3 &
0.32 & 15.5 &
0.63 & 3.8 &
0.56 & 17.5 &
0.89 & 1.9 &
0.87 & 2.6 &
0.91 & 0.3 &
0.90 & 2.6 \\
Nova3R$^{*}$~\cite{chennova3r} & 20K &
0.59 & 2.7 &
0.40 & 5.3 &
0.69 & 1.4 &
0.68 & 1.5 &
0.80 & 1.2 &
0.83 & 1.9 &
0.81 & 0.7 &
0.76 & 1.1 \\
MapAnything-V1.1~\cite{keetha2025mapanything} & 822K &
\cellcolor{tabsecond}0.13 & \cellcolor{tabfirst}\textbf{44.5} &
\cellcolor{tabfirst}\textbf{0.09} & \cellcolor{tabsecond}63.2 &
\cellcolor{tabsecond}0.16 & \cellcolor{tabfirst}\textbf{35.0} &
\cellcolor{tabthird}0.15 & \cellcolor{tabthird}35.1 &
0.95 & 0.9 &
0.97 & 0.5 &
0.94 & 0.9 &
0.95 & 1.4 \\
\midrule
\multicolumn{18}{l}{\textbf{RGB-supervised Feed-forward Gaussian Splatting}}\\
AnySplat~\cite{jiang2025anysplat} & 717K &
0.30 & 12.9 &
\cellcolor{tabthird}0.19 & 21.3 &
0.38 & 8.7 &
0.33 & 8.6 &
0.85 & 1.6 &
0.87 & 2.4 &
0.90 & 0.6 &
0.77 & 1.8 \\
NoPoSplat$^{*}$~\cite{ye2024noposplat} & 524K &
0.41 & 9.3 &
0.42 & 5.7 &
0.45 & 5.5 &
0.37 & 16.6 &
0.50 & 4.6 &
0.47 & 3.4 &
\cellcolor{tabthird}0.54 & \cellcolor{tabthird}3.6 &
\cellcolor{tabthird}0.48 & 6.9 \\
YoNoSplat~\cite{ye2025yonosplat} & 201K &
0.32 & 12.8 &
0.46 & 4.8 &
0.31 & 9.7 &
0.19 & 23.9 &
0.62 & 4.2 &
0.76 & 0.8 &
0.70 & 2.6 &
\cellcolor{tabsecond}0.40 & \cellcolor{tabthird}9.4 \\
ReSplat~\cite{xu2025resplat} & 104K &
\cellcolor{tabthird}0.19 & 22.6 &
\cellcolor{tabsecond}0.17 & 23.8 &
0.25 & 11.0 &
\cellcolor{tabthird}0.15 & 33.2 &
\cellcolor{tabsecond}0.40 & \cellcolor{tabsecond}8.8 &
\cellcolor{tabthird}0.31 & \cellcolor{tabthird}11.5 &
0.57 & 3.3 &
\cellcolor{tabfirst}\textbf{0.32} & \cellcolor{tabsecond}11.7 \\
TokenGS~\cite{tokengs2026} & 262K &
0.40 & 9.9 &
0.25 & 14.0 &
0.43 & 6.6 &
0.52 & 9.1 &
0.74 & 3.9 &
0.41 & 6.1 &
0.79 & 3.3 &
1.01 & 2.5 \\
GlobalSplat~\cite{itkin2026globalsplat} & 16K &
0.37 & 6.9 &
0.35 & 7.3 &
0.39 & 6.0 &
0.38 & 7.3 &
0.70 & 2.5 &
0.45 & 4.8 &
0.81 & 1.0 &
0.84 & 1.6 \\
C3G~\cite{an2025c3g} & 2K &
0.51 & 4.0 &
0.54 & 4.3 &
0.53 & 2.9 &
0.45 & 4.9 &
0.63 & 1.9 &
0.67 & 1.6 &
0.64 & 1.5 &
0.59 & 2.5 \\
\midrule
\multicolumn{18}{l}{\textbf{RGB+Depth-supervised Feed-forward Gaussian Splatting}}\\
DepthSplat~\cite{xu2024depthsplat} & 1.19M &
0.23 & 19.9 &
\cellcolor{tabthird}0.19 & 19.0 &
0.32 & 11.4 &
0.17 & 29.2 &
0.73 & 2.7 &
0.64 & 3.1 &
0.81 & 1.4 &
0.73 & 3.4 \\
ZipSplat~\cite{veicht2026zipsplat} & 41K &
0.32 & 14.0 &
\cellcolor{tabsecond}0.17 & 25.8 &
0.35 & 8.2 &
0.43 & 8.0 &
\cellcolor{tabthird}0.41 & \cellcolor{tabthird}8.3 &
\cellcolor{tabsecond}0.20 & \cellcolor{tabsecond}16.3 &
\cellcolor{tabsecond}0.52 & \cellcolor{tabsecond}3.7 &
0.52 & 4.7 \\
\midrule
\textbf{\coolname (Ours)} & 822K &
\cellcolor{tabfirst}\textbf{0.11} & \cellcolor{tabsecond}43.7 &
\cellcolor{tabfirst}\textbf{0.09} & \cellcolor{tabfirst}\textbf{65.2} &
\cellcolor{tabfirst}\textbf{0.13} & \cellcolor{tabsecond}27.6 &
\cellcolor{tabfirst}\textbf{0.10} & \cellcolor{tabsecond}38.3 &
\cellcolor{tabfirst}\textbf{0.37} & \cellcolor{tabfirst}\textbf{22.5} &
\cellcolor{tabfirst}\textbf{0.11} & \cellcolor{tabfirst}\textbf{45.6} &
\cellcolor{tabfirst}\textbf{0.51} & \cellcolor{tabfirst}\textbf{9.9} &
\cellcolor{tabthird}0.48 & \cellcolor{tabfirst}\textbf{12.1} \\
\bottomrule
\end{tabular}}
\end{table*}

\begin{table}[t]
\caption{\label{tab:optional_inputs}%
  \textbf{\coolname can optionally take 3D scene attributes as input to improve reconstruction.}
  We report $\absrel\downarrow$ and $\threshI\,\%\uparrow$ averaged over the $N=4$ input views and $K=4$ held-out novel views
  across ScanNet++V2, TartanAirV2, and ETH3D using median scale alignment.
  Best result per group in \textbf{bold}.
}
\centering
\scriptsize
\setlength\tabcolsep{1pt}
\begin{tabular}{l@{\hspace{12pt}}cc@{\hspace{12pt}}cc@{\hspace{12pt}}cc@{\hspace{12pt}}cc}
\toprule
& \multicolumn{2}{c@{\hspace{12pt}}}{\textbf{Avg}}
& \multicolumn{2}{c@{\hspace{12pt}}}{\textbf{ScanNet++V2}}
& \multicolumn{2}{c@{\hspace{12pt}}}{\textbf{TartanAirV2}}
& \multicolumn{2}{c}{\textbf{ETH3D}} \\
\textbf{Method}
& $\absrel\downarrow$ & $\threshI\,\%\uparrow$
& $\absrel\downarrow$ & $\threshI\,\%\uparrow$
& $\absrel\downarrow$ & $\threshI\,\%\uparrow$
& $\absrel\downarrow$ & $\threshI\,\%\uparrow$ \\
\midrule
\multicolumn{9}{l}{\textbf{a) Input: Images only}} \\[0.4em]
VGGT~\cite{wang2025vggt} & \cellcolor{tabthird}0.21 & \cellcolor{tabthird}33.5 & \cellcolor{tabthird}0.20 & \cellcolor{tabthird}35.8 & \cellcolor{tabthird}0.28 & \cellcolor{tabthird}18.4 & \cellcolor{tabsecond}0.16 & \cellcolor{tabfirst}\textbf{46.2} \\
DepthA\,3~\cite{lin2025depthanything3} & 0.48 & 12.1 & 0.33 & 15.2 & 0.58 & 3.8 & 0.53 & 17.3 \\
AnySplat~\cite{jiang2025anysplat} & 0.31 & 12.5 & \cellcolor{tabthird}0.20 & 20.6 & 0.39 & 8.7 & 0.34 & 8.4 \\
MapA~\cite{keetha2025mapanything} & \cellcolor{tabsecond}0.16 & \cellcolor{tabfirst}\textbf{44.2} & \cellcolor{tabsecond}0.11 & \cellcolor{tabsecond}61.2 & \cellcolor{tabsecond}0.20 & \cellcolor{tabfirst}\textbf{34.4} & \cellcolor{tabthird}0.17 & \cellcolor{tabthird}37.0 \\
\textbf{Ours-MapA} & \cellcolor{tabfirst}\textbf{0.12} & \cellcolor{tabsecond}43.6 & \cellcolor{tabfirst}\textbf{0.07} & \cellcolor{tabfirst}\textbf{64.4} & \cellcolor{tabfirst}\textbf{0.16} & \cellcolor{tabsecond}26.6 & \cellcolor{tabfirst}\textbf{0.12} & \cellcolor{tabsecond}39.8 \\
\midrule
\multicolumn{9}{l}{\textbf{b) Input: Images and Intrinsics}} \\[0.4em]
MapA~\cite{keetha2025mapanything} & \cellcolor{tabsecond}0.14 & \cellcolor{tabfirst}\textbf{50.4} & \cellcolor{tabsecond}0.10 & \cellcolor{tabsecond}62.2 & \cellcolor{tabsecond}0.18 & \cellcolor{tabfirst}\textbf{39.8} & \cellcolor{tabsecond}0.15 & \cellcolor{tabfirst}\textbf{49.3} \\
\textbf{Ours-MapA} & \cellcolor{tabfirst}\textbf{0.11} & \cellcolor{tabsecond}47.1 & \cellcolor{tabfirst}\textbf{0.07} & \cellcolor{tabfirst}\textbf{65.2} & \cellcolor{tabfirst}\textbf{0.15} & \cellcolor{tabsecond}29.5 & \cellcolor{tabfirst}\textbf{0.11} & \cellcolor{tabsecond}46.7 \\
\midrule
\multicolumn{9}{l}{\textbf{c) Input: Images, Intrinsics and Camera Poses}} \\[0.4em]
MapA~\cite{keetha2025mapanything} & \cellcolor{tabsecond}0.14 & \cellcolor{tabsecond}52.7 & \cellcolor{tabsecond}0.10 & \cellcolor{tabsecond}63.1 & \cellcolor{tabsecond}0.17 & \cellcolor{tabfirst}\textbf{44.7} & \cellcolor{tabsecond}0.15 & \cellcolor{tabsecond}50.3 \\
\textbf{Ours-MapA} & \cellcolor{tabfirst}\textbf{0.09} & \cellcolor{tabfirst}\textbf{56.5} & \cellcolor{tabfirst}\textbf{0.07} & \cellcolor{tabfirst}\textbf{66.1} & \cellcolor{tabfirst}\textbf{0.12} & \cellcolor{tabsecond}42.8 & \cellcolor{tabfirst}\textbf{0.09} & \cellcolor{tabfirst}\textbf{60.7} \\
\arrayrulecolor{black}\bottomrule
\end{tabular}%
\end{table}

\begin{figure*}[tb]
\centering
\includegraphics[width=\linewidth]{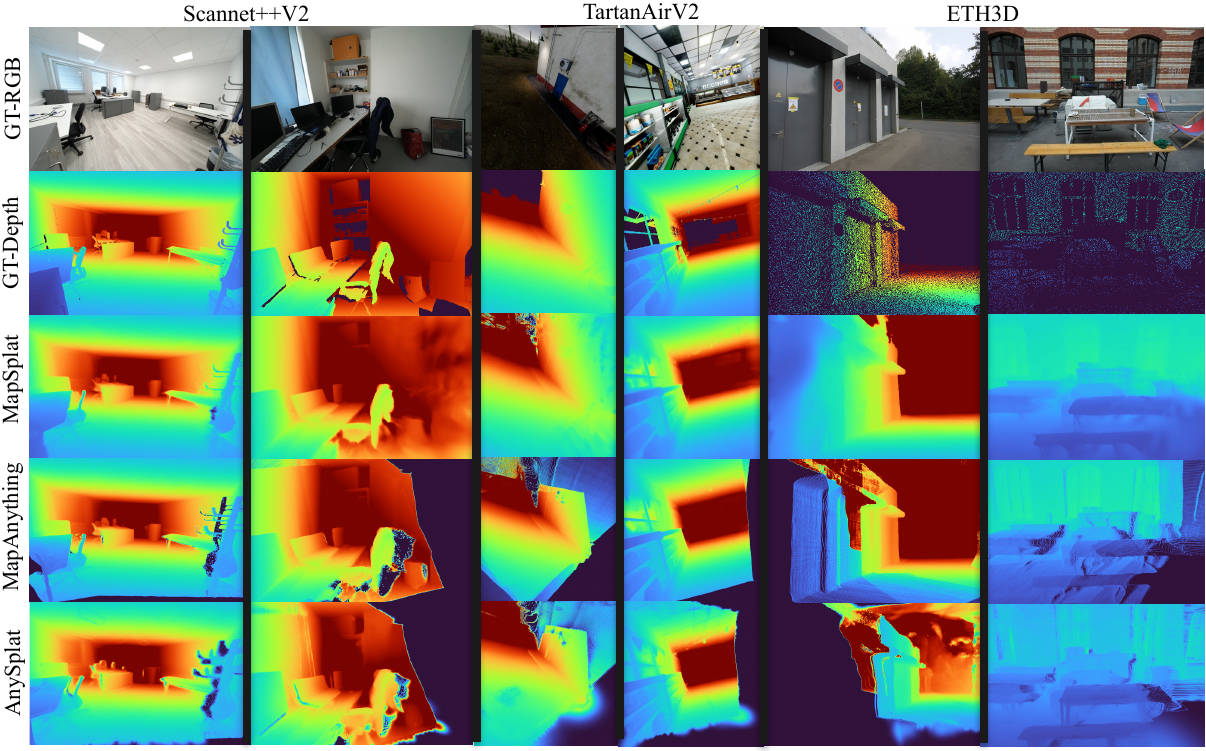}
\caption{\label{fig:qualitative}%
\textbf{Qualitative depth comparisons on ScanNet++, TartanAirV2, and ETH3D demonstrate \coolname's high-fidelity depth and 2.6D completion.}
Each column is a novel view held out from the input set; rows show the RGB image, the ground-truth depth, and predictions from \coolname, MapAnything, and AnySplat.
Because 2.5D baselines model only surfaces directly observed in the input views, MapAnything and AnySplat leave large holes (dark regions) at occluded and inter-view geometry, and their errors concentrate near object boundaries.
\coolname instead renders its Gaussian primitives into the novel view, recovering coherent and complete depth at exactly these surfaces while remaining consistent with the backbone on directly visible structure.
Note also that \coolname predicts plausible depth in regions where the ground truth itself is sparse or missing, most visibly on ETH3D. %
}
\end{figure*}

\subsection{Experimental Setup}

\paragraph{Datasets.}
We evaluate \coolname zero-shot on three held-out benchmarks: ScanNet++V2~\cite{yeshwanth2023scannet++},
ETH3D~\cite{schoeps2017eth3d}, and TartanAirV2~\cite{wang2020tartanair}, spanning indoor, outdoor, and synthetic scenes respectively.
Following MapAnything~\cite{keetha2025mapanything}, we first sample input views for each test scene using a random walk constrained by a pairwise covisibility threshold—which we set to 0.8. Next, we draw novel views uniformly among the remaining views that satisfy the same covisibility constraint with the input views. This enables us to test novel-view depth synthesis in a controlled setting. Traditional novel-view synthesis benchmarks sample both input and novel views randomly, hence sometimes suboptimally evaluating interpolation between a set of input views.

\vspace{-1.25em}

\paragraph{Metrics.}
We report the absolute relative depth error ($\absrel \downarrow$) and depth inlier ratio at threshold $1.03$ ($\threshI \uparrow$)~\cite{keetha2025mapanything}, both at the $N$ input views (directly observed surfaces) and at $K$ novel views withheld during inference (2.6D completion, the central capability of \coolname).
For novel-view evaluation of baselines, we project their fused 3D point cloud to novel views using ground-truth camera parameters.

\vspace{-1.25em}

\paragraph{Evaluation protocol.}
Novel-view synthesis is commonly evaluated with a two-forward-pass protocol: the model is first run on $N$ context views to predict geometry, then re-run with context \emph{and} novel views together to obtain novel camera poses, which are used to render from the first-pass geometry.
While this ensures self-consistency within the model's own coordinate frame, it entangles geometry prediction with target-view conditioning: the novel-view pose is inferred with the target image available, allowing subtle pose distortion to compensate for geometric inaccuracies.
Evaluation scores under this protocol can therefore reflect pose re-estimation quality as much as the accuracy of truly inferred geometry.
Critically, re-conditioning on the query image is unavailable in real deployment, where novel geometry must be predicted from context alone.

We instead adopt a single-pass, metric-consistent protocol.
Given $N$ context images, we run the model once to predict Gaussians and poses in a coordinate frame anchored to view~1.
We resolve metric scale by comparing the predicted point cloud --- built from rendered context-view depth and predicted poses --- to a GT point cloud built from GT context depth and GT poses, via either median scale alignment (reported in \cref{tab:covis_split}), an SIM(3) alignment, or no alignment i.e. direct metric space (other two alignments are reported in the supplement).
This scale factor is applied to Gaussian means and Gaussian scales.
The Gaussians are then rigidly transformed from the scaled model frame into the GT world frame, and rendered at the $K$ novel cameras using GT target poses.

\vspace{-1.25em}

\paragraph{Baselines.}
We compare against the three families of feed-forward methods grouped in \cref{tab:covis_split}: geometry predictors (\eg VGGT~\cite{wang2025vggt}, DepthAnything\,3~\cite{lin2025depthanything3}, and MapAnything-V1.1~\cite{keetha2025mapanything}, the frozen backbone of \coolname), Gaussian splatting models supervised with RGB rendering losses (\eg AnySplat~\cite{jiang2025anysplat}, ReSplat~\cite{xu2025resplat}), and Gaussian splatting models that additionally supervise rendered depth (DepthSplat~\cite{xu2024depthsplat}, ZipSplat~\cite{veicht2026zipsplat}, where only ZipSplat supervises depth on novel views).
All methods use $N=4$ input views, except methods restricted to two-view inputs (marked $^{*}$).
Feed-forward models predict per-view points, which when rendered to novel viewpoints may produce depth maps with holes.
We employ a simple post-processing step~\cite{keetha2024splatam} that scales each predicted point so that it projects back onto a pixel of fixed dimensions (\eg far-away points are scaled larger).
We find this to be a surprisingly strong baseline for novel-view depth synthesis. For all baselines, we adhere to the native resolution of the method for both input and depth rendering evaluation.

\subsection{Qualitative Results}

Figure~\ref{fig:qualitative} provides the clearest evidence of 2.6D completion.
The 2.5D baselines (MapAnything, AnySplat) show large errors at occluded regions, where no direct observation is available in the input views; \coolname recovers coherent geometry at exactly these surfaces.
At the same time, its depth maps remain consistent with the backbone on surfaces the input views observe directly.
Importantly, also note that \coolname infers depth for the non-visible surfaces (which are holes in MapAnything \& AnySplat predictions) and even for regions of the scene that are missing ground-truth depth annotations (the black pixels in rows 2, 4 \& 5).
We provide interactive visuals for all methods on the supplemental webpage.

\subsection{Depth Estimation Results}

\cref{tab:covis_split} reports novel-view depth accuracy separated into \emph{covisible} pixels (whose surface is visible in at least one input view) and \emph{non-covisible} pixels (visible in none of the input views); the latter is the direct test of 2.6D completion.

\vspace{-1em}

\paragraph{Changing the supervision signal completes the missing geometry.}
Every geometry predictor in \cref{tab:covis_split} fails catastrophically on non-covisible surfaces (relative errors of 0.8 or worse, inlier rates of at most 2\%): per-view supervision provides no learning signal for surfaces the inputs never see, however capable the backbone.
\coolname keeps the backbone frozen and changes only the training signal, yet cuts non-covisible error by 61\% relative to MapAnything-V1.1 and raises the strict inlier rate by 25$\times$.
On ScanNet++, the training domain, occlusion nearly stops mattering: non-covisible error (0.11) approaches covisible error (0.09).
The strongest Gaussian splatting competitors approach \coolname on average error but reach less than half its inlier rate; on ETH3D, the hardest transfer, several attain lower error while \coolname retains the best inlier rate (explored further in the supplement).

\vspace{-1em}

\paragraph{RGB rendering supervision does not fix this.}
Feed-forward Gaussian splatting methods render at novel views, yet supervising those renders with RGB leaves their geometry poor: most trail the pure backbone geometry predictors even on covisible pixels (e.g. AnySplat vs VGGT).
Methods that add input or novel view depth rendering losses on top of RGB (DepthSplat, ZipSplat) recover only part of the gap, consistent with our argument that appearance objectives repurpose geometric capacity.

\vspace{-1em}

\paragraph{Visible geometry improves rather than degrading.}
On covisible pixels, \coolname achieves the best average error in \cref{tab:covis_split}, matching or improving on its backbone's error across every benchmark.
Rendered-depth supervision from novel views thus improves the multi-view consistency of predictions on directly observed surfaces.

\subsection{Scaling to More Views at Test Time}
\label{sec:scaling}

\begin{figure}[t]
\centering
\includegraphics[width=\linewidth]{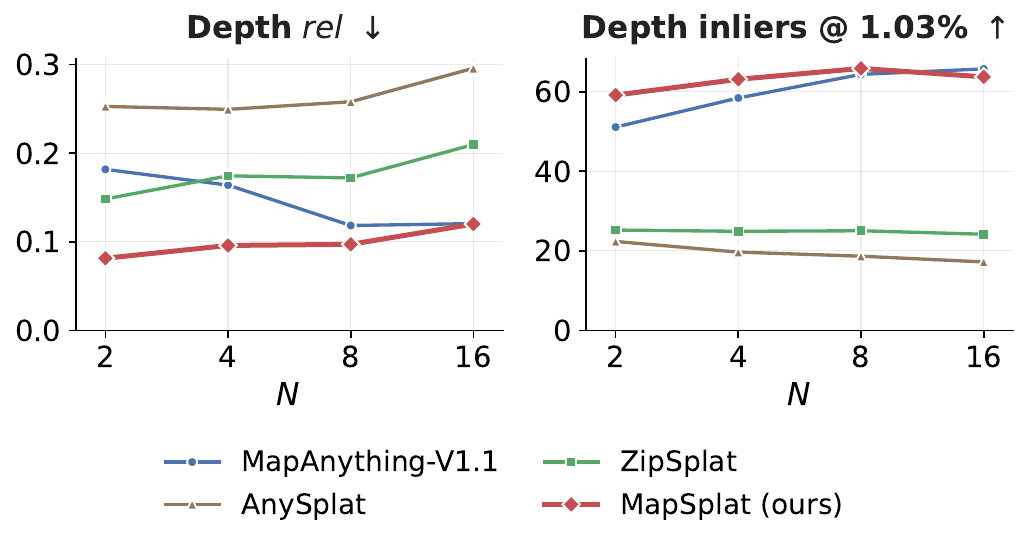}
\caption{\label{fig:scaling}%
\textbf{Novel-view depth performance across variable number of N input views.}
Even though \coolname is trained on $N\!=\!4$ views, it generalizes to both fewer and more views, outperforming the MapAnything baseline particularly for novel depthmap prediction with few views.
}
\end{figure}

Figure~\ref{fig:scaling} shows \coolname's behavior on ScanNet++ as the number of views grows at test time: trained with $N\!=\!K\!=\!4$, the model is evaluated with $N$ ranging from 2 to 16 input views and an equal number of held-out novel views.
MapAnything's novel-view accuracy improves as $N$ increases primarily because a denser input coverage leaves fewer holes in the projected output depth maps at novel views.

The Gaussian splatting baselines show no such trend: AnySplat and ZipSplat fail to improve, and even degrade, as views are added.
\coolname starts from a stronger baseline and maintains performance with additional views.

\subsection{Multi-Modal Inputs}
\label{sec:multimodal}

Table~\ref{tab:optional_inputs} evaluates \coolname when additional 3D metadata (intrinsics, camera poses) is available at test time, averaging performance over input and novel views (see individual split performance in supplement).
\coolname improves on its backbone's depth error in every input configuration, and the advantage persists as metadata is added. %

\section{Discussion \& Limitations}
\label{sec:discussion}

\coolname is a proof-of-concept that changing the supervision signal alone is sufficient to extend feed-forward geometry predictors beyond visible surfaces.
Several open directions and limitations remain, which we discuss below.

\vspace{-1em}

\paragraph{Low covisibility with sparse inputs makes the task generative.}
When covisibility between input and novel views drops substantially, and $N$ is small, the model must hallucinate geometry for regions with little or no observational evidence, and the task shifts from discriminative inference to generation.
\coolname, built on a discriminatively supervised backbone, is not designed for this regime; generative approaches~\cite{chennova3r} are likely better suited.
The 80\% covisibility threshold we adopt is a deliberate choice that keeps the problem in the discriminative regime where the backbone's geometric priors are most useful.

\vspace{-1em}

\paragraph{Training scale and zero-shot transfer.}
\coolname trains on a single indoor dataset (ScanNet++V2~\cite{yeshwanth2023scannet++}), yet already transfers zero-shot to ETH3D~\cite{schoeps2017eth3d} (outdoor) and TartanAirV2~\cite{wang2020tartanair} (synthetic), which are MapAnything's primary evaluation benchmarks.
Because \coolname's data requirements are identical to those of 2.5D feed-forward models (multi-view images with ground-truth depth), the same training recipe scales naturally to the data volumes used by frontier models such as DepthAnything\,3~\cite{lin2025depthanything3} and MapAnything~\cite{keetha2025mapanything} without any new data curation.
We view the current results as validating the supervision-signal insight and leave scaling to more training data as future work.

\vspace{-1em}

\paragraph{Prediction of only geometry.}
\coolname predicts geometry-only 3D Gaussians and does not model appearance.
This is a deliberate scope choice: the paper's central question is whether changing the supervision signal alone can extend 2.5D geometric priors to predict 3D, and adding RGB supervision would conflate this finding with appearance modeling.
On the practical side, the frozen backbone was trained for geometric prediction, not RGB regression, and we find that it does not propagate color information that the Gaussian head could decode.
Extending to full appearance prediction would likely require unfreezing and retraining the backbone, which we leave to future work.

\vspace{-1em}

\paragraph{Outdoor scenes and metric scale.}
Metric scale estimation is ill-posed for outdoor and in-the-wild scenes, and we observe that sky regions in particular cause problems: feed-forward geometry models produce erroneous, low-confidence depth predictions for the sky, which are typically masked out in standard depth visualizations but are not masked in our 3DGS-based rendering protocol.
This contributes to ETH3D showing the highest errors among our benchmarks for all methods (\cref{tab:covis_split}); we consider this a failure mode stemming from indoor-only training data combined with unreliable backbone predictions in sky regions.

\vspace{-1em}

\paragraph{Linear Gaussian count.}
All existing feed-forward geometry backbones, including our choice of MapAnything, predict a linearly growing number of tokens with the number of input images; \coolname inherits this property, producing $N \cdot H \cdot W$ Gaussians.
While the approach is architecturally generic and applies to any such backbone (\eg DUSt3R~\cite{wang2024dust3r}, VGGT~\cite{wang2025vggt}), this linear scaling means that for dense captures with high covisibility, overlapping views produce redundant Gaussians for the same surfaces.
Pruning or voxelization strategies, as explored in recent work~\cite{jiang2025anysplat, wang2025volsplat, veicht2026zipsplat}, could address this redundancy but are orthogonal to the supervision-signal contribution studied here.

\section{Conclusion}
\label{sec:conclusion}

We presented \coolname, which extends feed-forward geometry predictors from 2.5D (visible surfaces only) toward 2.6D by changing a single design choice: the supervision signal.
By predicting 3D Gaussian primitives and supervising rendered depth at $N$ input views and $K$ additional held-out views, \coolname learns to model partially occluded geometry without requiring any architectural changes.
The approach requires only a lightweight Gaussian head on top of a frozen geometry backbone and trains with the same multi-view datasets used by existing feed-forward models.
Despite training only on ScanNet++, \coolname generalizes zero-shot across indoor, outdoor, and synthetic benchmarks, consistently improving over the MapAnything~\cite{keetha2025mapanything} backbone on which it builds.
Our results suggest that the 2.5D limitation of prior work is a property of the training objective, not the network: the geometric priors already learned by large feed-forward models are rich enough to support 3D prediction once the right supervision unlocks them.

{
    \small
    \bibliographystyle{ieeenat_fullname}
    \bibliography{main}
}
\clearpage
\setcounter{page}{1}
\maketitlesupplementary

\section{Overview}

This appendix provides training details (\cref{sec:training_details}), novel-view depth accuracy under the $\operatorname{Sim}(3)$ and unaligned metric protocols (\cref{sec:alt_alignments}), input- and novel-view splits for the multi-modal input study (\cref{sec:multimodal_split}), a per-dataset analysis of evaluation-view covisibility on ETH3D and TartanAirV2 (\cref{sec:eth3d_analysis}), an ablation over which components of the backbone to unfreeze (\cref{sec:ablation}), and additional qualitative results on TartanAirV2 and ETH3D (\cref{sec:qualitative_suppl}).

\medskip
\noindent\textbf{Interactive project page.}
We additionally provide an interactive project page that includes 3D Gaussian visualizations and comparison sliders between methods.
We kindly encourage readers to open the \texttt{project\_page/index.html} webpage included in the supplementary zip using a local web browser.

\section{Training Details}
\label{sec:training_details}

We train for 10K iterations on 4 A6000 48GB GPUs, with a batch of 8 multi-view sets per GPU (32 sets per iteration).
After a linear warmup over the first 10\% of training, a half-cycle cosine schedule decays the learning rate of the convolutional branch for Gaussian prediction from $5\times10^{-5}$ to $2\times10^{-5}$, and that of the existing MapAnything heads (DPT, pose, scale) from $10^{-6}$ to $10^{-7}$.

\section{Novel-View Depth under Alternative Alignments}
\label{sec:alt_alignments}

\begin{table*}[t]
\caption{\label{tab:covis_split_sim3}%
  \textbf{\coolname's completion gains persist under $\operatorname{Sim}(3)$ alignment.}
  Same protocol and splits as \cref{tab:covis_split}, but predictions are aligned to ground truth with a full
  Sim(3) transform (rotation, translation and scale) rather than median scale only.
  Forgiving coordinate-frame error narrows the covisible gap between methods, yet the 2.5D predictors still
  collapse on non-covisible pixels, where \coolname remains the strongest on average.
  Best per column in \colorbox{tabfirst}{\textbf{green}}, second \colorbox{tabsecond}{yellow},
  third \colorbox{tabthird}{orange}. * indicates that the method uses N = 2.}
\centering
\scriptsize
\setlength\tabcolsep{2pt}
\resizebox{\textwidth}{!}{%
\begin{tabular}{l@{\hspace{6pt}}c@{\hspace{8pt}}%
  cc@{\hspace{4pt}}cc@{\hspace{4pt}}cc@{\hspace{4pt}}cc@{\hspace{10pt}}%
  cc@{\hspace{4pt}}cc@{\hspace{4pt}}cc@{\hspace{4pt}}cc}
\toprule
& & \multicolumn{8}{c@{\hspace{10pt}}}{\textbf{Covisible Pixels}}
& \multicolumn{8}{c}{\textbf{Non-Covisible Pixels}} \\
\cmidrule(r{10pt}){3-10}\cmidrule{11-18}
& & \multicolumn{2}{c@{\hspace{4pt}}}{\textbf{Avg}}
& \multicolumn{2}{c@{\hspace{4pt}}}{\textbf{ScanNet++V2}}
& \multicolumn{2}{c@{\hspace{4pt}}}{\textbf{TartanAirV2}}
& \multicolumn{2}{c@{\hspace{10pt}}}{\textbf{ETH3D}}
& \multicolumn{2}{c@{\hspace{4pt}}}{\textbf{Avg}}
& \multicolumn{2}{c@{\hspace{4pt}}}{\textbf{ScanNet++V2}}
& \multicolumn{2}{c@{\hspace{4pt}}}{\textbf{TartanAirV2}}
& \multicolumn{2}{c}{\textbf{ETH3D}} \\
\textbf{Method} & \textbf{\#G}
& $\absrel\downarrow$ & $\threshI\uparrow$ & $\absrel\downarrow$ & $\threshI\uparrow$ & $\absrel\downarrow$ & $\threshI\uparrow$ & $\absrel\downarrow$ & $\threshI\uparrow$ & $\absrel\downarrow$ & $\threshI\uparrow$ & $\absrel\downarrow$ & $\threshI\uparrow$ & $\absrel\downarrow$ & $\threshI\uparrow$ & $\absrel\downarrow$ & $\threshI\uparrow$ \\
\midrule
\multicolumn{18}{l}{\textbf{Geometry / Depth / Point Predictors}}\\
VGGT~\cite{wang2025vggt} & 822K &
\cellcolor{tabthird}0.14 & \cellcolor{tabthird}47.0 &
\cellcolor{tabsecond}0.11 & \cellcolor{tabthird}54.0 &
\cellcolor{tabthird}0.18 & \cellcolor{tabsecond}38.7 &
\cellcolor{tabfirst}\textbf{0.12} & \cellcolor{tabthird}48.2 &
0.83 & 6.8 &
0.67 & \cellcolor{tabthird}13.1 &
0.92 & \cellcolor{tabsecond}3.8 &
0.89 & 3.6 \\
DepthAnything\,3~\cite{lin2025depthanything3} & 822K &
0.17 & 37.6 &
0.15 & 34.1 &
0.24 & 24.5 &
\cellcolor{tabsecond}0.13 & \cellcolor{tabfirst}\textbf{54.2} &
0.86 & 4.8 &
0.71 & 8.5 &
0.90 & 2.4 &
0.96 & 3.5 \\
DepthAnything\,3 (nested) & 822K &
0.19 & 36.8 &
\cellcolor{tabthird}0.14 & 35.8 &
0.25 & 24.2 &
0.17 & \cellcolor{tabsecond}50.5 &
0.86 & 5.0 &
0.70 & 9.2 &
0.89 & 2.3 &
0.97 & 3.5 \\
Nova3R$^{*}$~\cite{chennova3r} & 20K &
0.59 & 2.7 &
0.40 & 5.3 &
0.69 & 1.4 &
0.67 & 1.5 &
0.80 & 1.3 &
0.83 & 1.9 &
0.81 & 0.7 &
0.75 & 1.2 \\
MapAnything-V1.1~\cite{keetha2025mapanything} & 822K &
\cellcolor{tabsecond}0.13 & \cellcolor{tabfirst}\textbf{51.6} &
\cellcolor{tabfirst}\textbf{0.09} & \cellcolor{tabsecond}67.3 &
\cellcolor{tabsecond}0.15 & \cellcolor{tabfirst}\textbf{43.5} &
\cellcolor{tabthird}0.14 & 44.0 &
0.90 & 3.8 &
0.85 & 6.9 &
0.95 & 1.7 &
0.91 & 2.9 \\
\midrule
\multicolumn{18}{l}{\textbf{RGB-supervised Feed-forward Gaussian Splatting}}\\
AnySplat~\cite{jiang2025anysplat} & 717K &
0.44 & 13.8 &
0.22 & 25.7 &
0.47 & 10.6 &
0.63 & 5.0 &
0.91 & 1.6 &
0.82 & 3.9 &
0.95 & 0.4 &
0.95 & 0.4 \\
NoPoSplat$^{*}$~\cite{ye2024noposplat} & 524K &
0.44 & 8.8 &
0.38 & 6.2 &
0.51 & 6.1 &
0.44 & 14.1 &
\cellcolor{tabthird}0.57 & 3.7 &
0.50 & 3.2 &
\cellcolor{tabthird}0.59 & 2.9 &
0.62 & 5.2 \\
YoNoSplat~\cite{ye2025yonosplat} & 201K &
0.31 & 12.3 &
0.36 & 5.9 &
0.29 & 10.0 &
0.27 & 20.9 &
0.59 & 3.4 &
0.63 & 1.9 &
0.64 & 2.4 &
\cellcolor{tabsecond}0.50 & \cellcolor{tabthird}5.8 \\
ReSplat~\cite{xu2025resplat} & 104K &
0.21 & 22.3 &
0.17 & 25.1 &
0.24 & 11.3 &
0.21 & 30.5 &
\cellcolor{tabsecond}0.43 & \cellcolor{tabthird}7.3 &
\cellcolor{tabthird}0.35 & 9.3 &
\cellcolor{tabsecond}0.58 & \cellcolor{tabthird}3.0 &
\cellcolor{tabfirst}\textbf{0.36} & \cellcolor{tabsecond}9.7 \\
TokenGS~\cite{tokengs2026} & 262K &
0.37 & 8.6 &
0.24 & 15.6 &
0.41 & 5.4 &
0.45 & 4.8 &
0.70 & 3.0 &
0.47 & 5.6 &
0.81 & 1.5 &
0.83 & 1.8 \\
GlobalSplat~\cite{itkin2026globalsplat} & 16K &
0.35 & 7.8 &
0.32 & 8.6 &
0.37 & 6.2 &
0.36 & 8.6 &
0.70 & 2.9 &
0.47 & 5.1 &
0.77 & 2.0 &
0.85 & 1.6 \\
C3G~\cite{an2025c3g} & 2K &
0.56 & 3.5 &
0.52 & 3.9 &
0.63 & 2.6 &
0.53 & 4.1 &
0.75 & 1.3 &
0.73 & 1.2 &
0.79 & 1.4 &
0.74 & 1.3 \\
\midrule
\multicolumn{18}{l}{\textbf{RGB+Depth-supervised Feed-forward Gaussian Splatting}}\\
DepthSplat~\cite{xu2024depthsplat} & 1.19M &
0.25 & 20.1 &
0.19 & 20.9 &
0.32 & 12.0 &
0.23 & 27.5 &
0.79 & 2.1 &
0.72 & 2.8 &
0.86 & 0.8 &
0.78 & 2.6 \\
ZipSplat~\cite{veicht2026zipsplat} & 41K &
0.37 & 16.1 &
0.15 & 30.8 &
0.41 & 10.6 &
0.55 & 6.9 &
\cellcolor{tabthird}0.57 & \cellcolor{tabsecond}7.5 &
\cellcolor{tabsecond}0.22 & \cellcolor{tabsecond}17.8 &
0.74 & 2.7 &
0.75 & 2.1 \\
\midrule
\textbf{\coolname (Ours)} & 822K &
\cellcolor{tabfirst}\textbf{0.11} & \cellcolor{tabsecond}48.5 &
\cellcolor{tabfirst}\textbf{0.09} & \cellcolor{tabfirst}\textbf{70.6} &
\cellcolor{tabfirst}\textbf{0.12} & \cellcolor{tabthird}38.0 &
\cellcolor{tabfirst}\textbf{0.12} & 36.9 &
\cellcolor{tabfirst}\textbf{0.40} & \cellcolor{tabfirst}\textbf{23.0} &
\cellcolor{tabfirst}\textbf{0.11} & \cellcolor{tabfirst}\textbf{48.3} &
\cellcolor{tabfirst}\textbf{0.56} & \cellcolor{tabfirst}\textbf{9.4} &
\cellcolor{tabthird}0.53 & \cellcolor{tabfirst}\textbf{11.2} \\
\bottomrule
\end{tabular}}
\end{table*}

\begin{table*}[t]
\caption{\label{tab:covis_split_asis}%
  \textbf{\coolname predicts accurate geometry directly in metric scale.}
  Same splits and protocol as \cref{tab:covis_split}, but predictions are evaluated \emph{as-is} against
  ground truth without any alignment.
  We compare against the metric-scale-capable baselines; \coolname improves over its backbone on both splits.
  {\em To the best of our knowledge, \coolname is the first work to predict 3D Gaussians in metric-scale directly from unposed images.}
  Best per column in \colorbox{tabfirst}{\textbf{green}}, second \colorbox{tabsecond}{yellow},
  third \colorbox{tabthird}{orange}.}
\centering
\scriptsize
\setlength\tabcolsep{2pt}
\resizebox{\textwidth}{!}{%
\begin{tabular}{l@{\hspace{6pt}}c@{\hspace{8pt}}%
  cc@{\hspace{4pt}}cc@{\hspace{4pt}}cc@{\hspace{4pt}}cc@{\hspace{10pt}}%
  cc@{\hspace{4pt}}cc@{\hspace{4pt}}cc@{\hspace{4pt}}cc}
\toprule
& & \multicolumn{8}{c@{\hspace{10pt}}}{\textbf{Covisible Pixels}}
& \multicolumn{8}{c}{\textbf{Non-Covisible Pixels}} \\
\cmidrule(r{10pt}){3-10}\cmidrule{11-18}
& & \multicolumn{2}{c@{\hspace{4pt}}}{\textbf{Avg}}
& \multicolumn{2}{c@{\hspace{4pt}}}{\textbf{ScanNet++V2}}
& \multicolumn{2}{c@{\hspace{4pt}}}{\textbf{TartanAirV2}}
& \multicolumn{2}{c@{\hspace{10pt}}}{\textbf{ETH3D}}
& \multicolumn{2}{c@{\hspace{4pt}}}{\textbf{Avg}}
& \multicolumn{2}{c@{\hspace{4pt}}}{\textbf{ScanNet++V2}}
& \multicolumn{2}{c@{\hspace{4pt}}}{\textbf{TartanAirV2}}
& \multicolumn{2}{c}{\textbf{ETH3D}} \\
\textbf{Method} & \textbf{\#G}
& $\absrel\downarrow$ & $\threshI\uparrow$ & $\absrel\downarrow$ & $\threshI\uparrow$ & $\absrel\downarrow$ & $\threshI\uparrow$ & $\absrel\downarrow$ & $\threshI\uparrow$ & $\absrel\downarrow$ & $\threshI\uparrow$ & $\absrel\downarrow$ & $\threshI\uparrow$ & $\absrel\downarrow$ & $\threshI\uparrow$ & $\absrel\downarrow$ & $\threshI\uparrow$ \\
\midrule
DepthAnything\,3 (nested) & 822K &
\cellcolor{tabthird}0.72 & \cellcolor{tabthird}4.3 &
\cellcolor{tabsecond}0.51 & \cellcolor{tabthird}8.0 &
\cellcolor{tabthird}0.81 & \cellcolor{tabthird}0.8 &
\cellcolor{tabthird}0.84 & \cellcolor{tabthird}4.1 &
\cellcolor{tabsecond}0.92 & \cellcolor{tabsecond}0.9 &
\cellcolor{tabsecond}0.90 & \cellcolor{tabsecond}1.2 &
\cellcolor{tabthird}0.94 & \cellcolor{tabthird}0.2 &
\cellcolor{tabthird}0.94 & \cellcolor{tabsecond}1.5 \\
MapAnything-V1.1~\cite{keetha2025mapanything} & 822K &
\cellcolor{tabsecond}0.24 & \cellcolor{tabsecond}22.3 &
\cellcolor{tabfirst}\textbf{0.11} & \cellcolor{tabsecond}44.0 &
\cellcolor{tabsecond}0.33 & \cellcolor{tabsecond}6.8 &
\cellcolor{tabsecond}0.28 & \cellcolor{tabsecond}16.1 &
\cellcolor{tabthird}0.94 & \cellcolor{tabthird}0.8 &
\cellcolor{tabthird}0.97 & \cellcolor{tabthird}0.6 &
\cellcolor{tabsecond}0.93 & \cellcolor{tabsecond}0.6 &
\cellcolor{tabsecond}0.93 & \cellcolor{tabthird}1.1 \\
\textbf{\coolname (Ours)} & 822K &
\cellcolor{tabfirst}\textbf{0.20} & \cellcolor{tabfirst}\textbf{23.6} &
\cellcolor{tabfirst}\textbf{0.11} & \cellcolor{tabfirst}\textbf{46.7} &
\cellcolor{tabfirst}\textbf{0.28} & \cellcolor{tabfirst}\textbf{7.7} &
\cellcolor{tabfirst}\textbf{0.22} & \cellcolor{tabfirst}\textbf{16.5} &
\cellcolor{tabfirst}\textbf{0.40} & \cellcolor{tabfirst}\textbf{16.5} &
\cellcolor{tabfirst}\textbf{0.12} & \cellcolor{tabfirst}\textbf{37.4} &
\cellcolor{tabfirst}\textbf{0.55} & \cellcolor{tabfirst}\textbf{5.0} &
\cellcolor{tabfirst}\textbf{0.53} & \cellcolor{tabfirst}\textbf{7.0} \\
\bottomrule
\end{tabular}}
\end{table*}

The main paper's evaluation protocol resolves metric scale via median scale alignment (\cref{tab:covis_split}).
Here we report the two remaining protocols: a full $\operatorname{Sim}(3)$ alignment (\cref{tab:covis_split_sim3}), which additionally forgives global rotation and translation error, and no alignment at all (\cref{tab:covis_split_asis}), which scores raw metric-scale predictions as-is.

\paragraph{Sim(3) alignment.}
\cref{tab:covis_split_sim3} repeats the covisibility-split evaluation of \cref{tab:covis_split} with a full $\operatorname{Sim}(3)$ alignment (rotation, translation, and scale) in place of median scale alignment.
Because $\operatorname{Sim}(3)$ forgives global pose and scale errors, it isolates the quality of the predicted geometry from the quality of the predicted coordinate frame.
The main paper's conclusions hold under this more forgiving protocol.
Methods that predict in normalized coordinate frames benefit the most on covisible pixels (\eg DepthAnything\,3 improves its average $\absrel$ from 0.47 to 0.17), whereas \coolname and its metric-scale backbone barely move, indicating that their predictions are already metrically well-anchored.
On non-covisible pixels, every 2.5D geometry predictor still collapses ($\absrel \geq 0.80$): their failure at unseen surfaces is not a coordinate-frame artifact, as there is simply no predicted geometry to align.
\coolname remains the strongest model on both splits, achieving the best average covisible $\absrel$ (0.11) and reducing average non-covisible $\absrel$ from its backbone's 0.90 to 0.40 while improving $\threshI$ from 3.8\% to 23.0\%.
On ETH3D non-covisible pixels, ReSplat attains a lower relative error while \coolname retains the best inlier rate, the same trade-off discussed in \cref{sec:eth3d_analysis}.

\paragraph{Metric space, without alignment.}
\cref{tab:covis_split_asis} drops alignment entirely: predictions are compared to ground truth in absolute metric scale, the setting a deployed system faces when no rescaling reference is available.
Only methods with metric-scale outputs are comparable in this regime, so the comparison is restricted to the backbone and DepthAnything\,3.
\coolname preserves its backbone's metric anchoring at covisible pixels (both reach $\absrel = 0.11$ on ScanNet++V2) while extending it beyond the visible surface: average non-covisible $\absrel$ drops from 0.94 to 0.40 and $\threshI$ rises from 0.8\% to 16.5\%, strongest on ScanNet++V2 (0.97 to 0.12).
The Gaussian head therefore adds 2.6D completion without sacrificing the absolute-scale accuracy that alignment-based protocols hide; to the best of our knowledge, \coolname is the first method to predict metric-scale 3D Gaussians directly from unposed images.

\section{Multi-Modal Input Results Split into Input and Novel Views}
\label{sec:multimodal_split}

\begin{table*}[t]
\caption{\label{tab:optional_inputs_split}%
  \textbf{Even with ground-truth cameras, feed-forward Gaussian baselines trail \coolname at novel views.}
  This table breaks down the result in Table \ref{tab:optional_inputs} in the main paper into novel and input views. We report $\absrel\downarrow$ and $\threshI\,\%\uparrow$ separately over the $N=4$ \emph{input} views and the
  $K=4$ held-out \emph{novel} views, using median scale alignment.
  Each baseline is evaluated with the inputs it was trained to consume.
  Methods in (b) receive ground-truth intrinsics, and methods in (c)
  additionally receive ground-truth camera poses.
  \coolname and MapAnything support all three configurations and appear in each group.
  Notably, \coolname run on images alone (a) outperforms every pose-consuming baseline in (c) at novel views.
  Best per column within each group in \colorbox{tabfirst}{\textbf{green}}, second \colorbox{tabsecond}{yellow},
  third \colorbox{tabthird}{orange}. * indicates that the method uses N = 2.}
\centering
\scriptsize
\setlength\tabcolsep{2pt}
\resizebox{\textwidth}{!}{%
\begin{tabular}{l@{\hspace{8pt}}%
  cc@{\hspace{4pt}}cc@{\hspace{4pt}}cc@{\hspace{4pt}}cc@{\hspace{10pt}}%
  cc@{\hspace{4pt}}cc@{\hspace{4pt}}cc@{\hspace{4pt}}cc}
\toprule
& \multicolumn{8}{c@{\hspace{10pt}}}{\textbf{Input Views} ($N=4$)}
& \multicolumn{8}{c}{\textbf{Novel Views} ($K=4$)} \\
\cmidrule(r{10pt}){2-9}\cmidrule{10-17}
& \multicolumn{2}{c@{\hspace{4pt}}}{\textbf{Avg}}
& \multicolumn{2}{c@{\hspace{4pt}}}{\textbf{ScanNet++V2}}
& \multicolumn{2}{c@{\hspace{4pt}}}{\textbf{TartanAirV2}}
& \multicolumn{2}{c@{\hspace{10pt}}}{\textbf{ETH3D}}
& \multicolumn{2}{c@{\hspace{4pt}}}{\textbf{Avg}}
& \multicolumn{2}{c@{\hspace{4pt}}}{\textbf{ScanNet++V2}}
& \multicolumn{2}{c@{\hspace{4pt}}}{\textbf{TartanAirV2}}
& \multicolumn{2}{c}{\textbf{ETH3D}} \\
\textbf{Method}
& $\absrel\downarrow$ & $\threshI\uparrow$ & $\absrel\downarrow$ & $\threshI\uparrow$ & $\absrel\downarrow$ & $\threshI\uparrow$ & $\absrel\downarrow$ & $\threshI\uparrow$ & $\absrel\downarrow$ & $\threshI\uparrow$ & $\absrel\downarrow$ & $\threshI\uparrow$ & $\absrel\downarrow$ & $\threshI\uparrow$ & $\absrel\downarrow$ & $\threshI\uparrow$ \\
\midrule
\multicolumn{17}{l}{\textbf{a) Input: Images only}} \\[0.3em]
VGGT~\cite{wang2025vggt} &
\cellcolor{tabsecond}0.14 & \cellcolor{tabthird}38.2 &
\cellcolor{tabsecond}0.15 & \cellcolor{tabthird}37.5 &
\cellcolor{tabthird}0.20 & \cellcolor{tabthird}21.3 &
\cellcolor{tabfirst}\textbf{0.07} & \cellcolor{tabfirst}\textbf{55.8} &
\cellcolor{tabthird}0.29 & \cellcolor{tabthird}28.8 &
\cellcolor{tabthird}0.25 & \cellcolor{tabthird}34.2 &
\cellcolor{tabthird}0.36 & \cellcolor{tabthird}15.5 &
\cellcolor{tabsecond}0.25 & \cellcolor{tabfirst}\textbf{36.6} \\
DepthAnything\,3~\cite{lin2025depthanything3} &
0.44 & 13.8 &
0.30 & 15.6 &
0.53 & 4.2 &
0.48 & 21.5 &
0.52 & 10.4 &
0.37 & 14.7 &
0.62 & 3.3 &
0.57 & 13.0 \\
AnySplat~\cite{jiang2025anysplat} &
\cellcolor{tabthird}0.25 & 13.6 &
\cellcolor{tabthird}0.16 & 21.4 &
0.33 & 10.0 &
\cellcolor{tabthird}0.27 & 9.5 &
0.37 & 11.4 &
\cellcolor{tabthird}0.25 & 19.7 &
0.46 & 7.3 &
0.40 & 7.3 \\
C3G~\cite{an2025c3g} &
0.50 & 4.2 &
0.48 & 4.4 &
0.55 & 3.3 &
0.48 & 4.8 &
0.55 & 3.6 &
0.55 & 4.1 &
0.55 & 2.7 &
0.55 & 3.9 \\
ZipSplat~\cite{veicht2026zipsplat} &
0.47 & 9.0 &
0.30 & 7.9 &
0.33 & 6.8 &
0.77 & 12.3 &
0.51 & 7.8 &
0.35 & 7.7 &
0.41 & 6.0 &
0.76 & 9.8 \\
MapAnything-V1.1~\cite{keetha2025mapanything} &
\cellcolor{tabfirst}\textbf{0.08} & \cellcolor{tabfirst}\textbf{49.7} &
\cellcolor{tabfirst}\textbf{0.05} & \cellcolor{tabsecond}64.0 &
\cellcolor{tabfirst}\textbf{0.10} & \cellcolor{tabfirst}\textbf{39.8} &
\cellcolor{tabsecond}0.08 & \cellcolor{tabsecond}45.3 &
\cellcolor{tabsecond}0.24 & \cellcolor{tabsecond}38.7 &
\cellcolor{tabsecond}0.16 & \cellcolor{tabsecond}58.4 &
\cellcolor{tabsecond}0.29 & \cellcolor{tabfirst}\textbf{29.1} &
\cellcolor{tabthird}0.26 & \cellcolor{tabthird}28.6 \\
\textbf{\coolname} &
\cellcolor{tabfirst}\textbf{0.08} & \cellcolor{tabsecond}46.6 &
\cellcolor{tabfirst}\textbf{0.05} & \cellcolor{tabfirst}\textbf{65.6} &
\cellcolor{tabsecond}0.12 & \cellcolor{tabsecond}29.0 &
\cellcolor{tabsecond}0.08 & \cellcolor{tabthird}45.0 &
\cellcolor{tabfirst}\textbf{0.16} & \cellcolor{tabfirst}\textbf{40.6} &
\cellcolor{tabfirst}\textbf{0.10} & \cellcolor{tabfirst}\textbf{63.1} &
\cellcolor{tabfirst}\textbf{0.21} & \cellcolor{tabsecond}24.1 &
\cellcolor{tabfirst}\textbf{0.17} & \cellcolor{tabsecond}34.5 \\
\midrule
\multicolumn{17}{l}{\textbf{b) Input: Images and Intrinsics}} \\[0.3em]
NoPoSplat$^{*}$~\cite{ye2024noposplat} &
0.34 & 11.2 &
\cellcolor{tabsecond}0.40 & \cellcolor{tabthird}5.7 &
0.33 & 8.9 &
0.30 & 18.9 &
0.45 & 7.5 &
\cellcolor{tabthird}0.43 & \cellcolor{tabthird}5.4 &
0.48 & 5.0 &
0.43 & 12.1 \\
YoNoSplat~\cite{ye2025yonosplat} &
\cellcolor{tabthird}0.31 & \cellcolor{tabthird}14.0 &
\cellcolor{tabthird}0.44 & 4.6 &
\cellcolor{tabthird}0.28 & \cellcolor{tabthird}9.3 &
\cellcolor{tabthird}0.20 & \cellcolor{tabthird}28.2 &
\cellcolor{tabthird}0.38 & \cellcolor{tabthird}11.0 &
0.48 & 4.5 &
\cellcolor{tabthird}0.37 & \cellcolor{tabthird}8.5 &
\cellcolor{tabthird}0.27 & \cellcolor{tabthird}19.9 \\
MapAnything-V1.1~\cite{keetha2025mapanything} &
\cellcolor{tabfirst}\textbf{0.06} & \cellcolor{tabfirst}\textbf{57.2} &
\cellcolor{tabfirst}\textbf{0.05} & \cellcolor{tabsecond}65.0 &
\cellcolor{tabfirst}\textbf{0.08} & \cellcolor{tabfirst}\textbf{46.7} &
\cellcolor{tabfirst}\textbf{0.05} & \cellcolor{tabfirst}\textbf{60.0} &
\cellcolor{tabsecond}0.23 & \cellcolor{tabsecond}43.6 &
\cellcolor{tabsecond}0.16 & \cellcolor{tabsecond}59.4 &
\cellcolor{tabsecond}0.28 & \cellcolor{tabfirst}\textbf{32.9} &
\cellcolor{tabsecond}0.24 & \cellcolor{tabsecond}38.6 \\
\textbf{\coolname} &
\cellcolor{tabsecond}0.07 & \cellcolor{tabsecond}50.1 &
\cellcolor{tabfirst}\textbf{0.05} & \cellcolor{tabfirst}\textbf{66.4} &
\cellcolor{tabsecond}0.11 & \cellcolor{tabsecond}32.0 &
\cellcolor{tabsecond}0.06 & \cellcolor{tabsecond}51.9 &
\cellcolor{tabfirst}\textbf{0.15} & \cellcolor{tabfirst}\textbf{44.2} &
\cellcolor{tabfirst}\textbf{0.10} & \cellcolor{tabfirst}\textbf{64.0} &
\cellcolor{tabfirst}\textbf{0.20} & \cellcolor{tabsecond}27.0 &
\cellcolor{tabfirst}\textbf{0.15} & \cellcolor{tabfirst}\textbf{41.5} \\
\midrule
\multicolumn{17}{l}{\textbf{c) Input: Images, Intrinsics and Camera Poses}} \\[0.3em]
DepthSplat~\cite{xu2024depthsplat} &
0.17 & 24.0 &
0.14 & 20.5 &
\cellcolor{tabthird}0.27 & \cellcolor{tabthird}12.4 &
\cellcolor{tabthird}0.10 & 39.2 &
0.30 & 17.6 &
0.23 & 17.7 &
0.41 & 8.9 &
0.26 & 26.1 \\
GlobalSplat~\cite{itkin2026globalsplat} &
0.34 & 7.2 &
0.31 & 7.3 &
0.38 & 5.9 &
0.33 & 8.4 &
0.44 & 6.0 &
0.36 & 7.1 &
0.47 & 4.9 &
0.48 & 5.9 \\
ReSplat~\cite{xu2025resplat} &
\cellcolor{tabthird}0.16 & \cellcolor{tabthird}25.2 &
\cellcolor{tabsecond}0.12 & 24.2 &
\cellcolor{tabsecond}0.22 & 11.2 &
0.13 & \cellcolor{tabthird}40.1 &
\cellcolor{tabthird}0.23 & \cellcolor{tabthird}20.0 &
0.18 & 22.7 &
\cellcolor{tabthird}0.31 & \cellcolor{tabthird}9.5 &
\cellcolor{tabsecond}0.18 & \cellcolor{tabthird}27.9 \\
ZipSplat~\cite{veicht2026zipsplat} &
0.25 & 14.7 &
\cellcolor{tabthird}0.13 & \cellcolor{tabthird}25.8 &
0.32 & 9.4 &
0.30 & 8.9 &
0.31 & 13.3 &
\cellcolor{tabthird}0.17 & \cellcolor{tabthird}24.9 &
0.38 & 7.7 &
0.37 & 7.4 \\
TokenGS~\cite{tokengs2026} &
0.43 & 9.9 &
0.22 & 13.9 &
0.52 & 7.1 &
0.55 & 8.8 &
0.45 & 8.6 &
0.27 & 13.3 &
0.51 & 5.7 &
0.58 & 6.6 \\
MapAnything-V1.1~\cite{keetha2025mapanything} &
\cellcolor{tabsecond}0.06 & \cellcolor{tabsecond}59.9 &
\cellcolor{tabfirst}\textbf{0.05} & \cellcolor{tabsecond}66.0 &
\cellcolor{tabfirst}\textbf{0.07} & \cellcolor{tabfirst}\textbf{53.0} &
\cellcolor{tabsecond}0.06 & \cellcolor{tabsecond}60.7 &
\cellcolor{tabsecond}0.22 & \cellcolor{tabsecond}45.5 &
\cellcolor{tabsecond}0.16 & \cellcolor{tabsecond}60.3 &
\cellcolor{tabsecond}0.27 & \cellcolor{tabsecond}36.4 &
\cellcolor{tabthird}0.25 & \cellcolor{tabsecond}39.8 \\
\textbf{\coolname} &
\cellcolor{tabfirst}\textbf{0.05} & \cellcolor{tabfirst}\textbf{61.0} &
\cellcolor{tabfirst}\textbf{0.05} & \cellcolor{tabfirst}\textbf{67.4} &
\cellcolor{tabfirst}\textbf{0.07} & \cellcolor{tabsecond}48.2 &
\cellcolor{tabfirst}\textbf{0.04} & \cellcolor{tabfirst}\textbf{67.3} &
\cellcolor{tabfirst}\textbf{0.13} & \cellcolor{tabfirst}\textbf{52.1} &
\cellcolor{tabfirst}\textbf{0.09} & \cellcolor{tabfirst}\textbf{64.9} &
\cellcolor{tabfirst}\textbf{0.17} & \cellcolor{tabfirst}\textbf{37.4} &
\cellcolor{tabfirst}\textbf{0.14} & \cellcolor{tabfirst}\textbf{54.0} \\
\bottomrule
\end{tabular}}
\end{table*}

\cref{tab:optional_inputs_split} expands the averages of \cref{tab:optional_inputs} in the main paper, reporting performance separately at the $N=4$ input views and the $K=4$ held-out novel views.
It also places every baseline in the group matching the ground-truth camera information it consumes at test time, so methods in groups (b) and (c) are evaluated \emph{with} ground-truth intrinsics and poses respectively.
{\em Importantly, these are the same input configurations used for all Gaussian splatting baselines in the main paper}; in particular, the ZipSplat results in \cref{tab:covis_split} use ground-truth intrinsics and poses.
Two observations stand out.
First, relative to its backbone, \coolname stays within 0.01 $\absrel$ at input views in every configuration while separating clearly at novel views (average $\absrel$ of 0.16 vs.\ 0.24 with images only, widening to 0.13 vs.\ 0.22 with intrinsics and poses): extra metadata sharpens both models on directly observed surfaces, but only the rendering-supervised Gaussian head converts better-anchored cameras into better novel-view geometry.
Second, ground-truth cameras do not rescue the Gaussian splatting baselines: even the strongest pose-consuming method, ReSplat, trails \coolname run on images alone at novel views (average $\absrel$ 0.23 vs.\ 0.16).
ZipSplat, the only GS baseline that runs both with and without cameras, illustrates the same point: ground-truth poses improve its average novel-view $\absrel$ from 0.51 to 0.31, yet both configurations remain well behind \coolname given images alone.

\section{Per-Dataset Analysis: ETH3D and TartanAirV2}
\label{sec:eth3d_analysis}

\begin{figure}[t]
\centering
\includegraphics[width=0.85\linewidth]{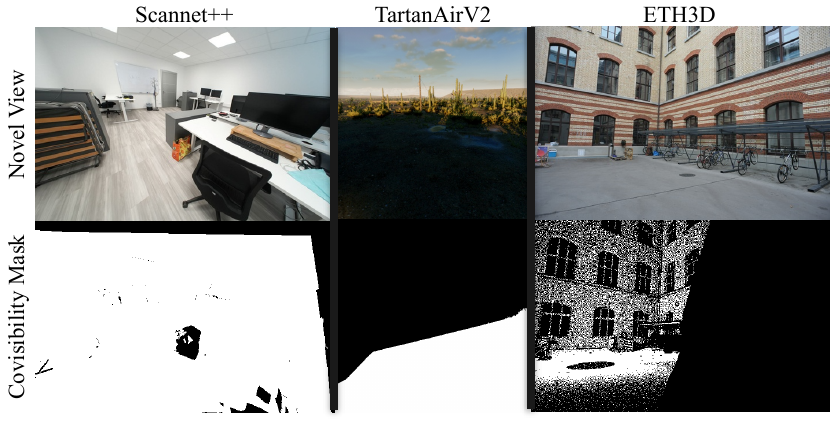}
\caption{\label{fig:covisibility_datasets}%
\textbf{Sampled evaluation views on ETH3D and TartanAirV2 are less covisible than \coolname's ScanNet++V2 training distribution.}
We visualize novel views and their covisibility masks for representative scenes from each benchmark.
As both ETH3D and TartanAirV2 are sparsely captured (compared to ScanNet++V2), the covisibility threshold needs to be relaxed, thereby admitting low-covisibility novel views.
}
\end{figure}

Two per-dataset patterns in \cref{tab:covis_split} share one cause: the sampled evaluation views on ETH3D and TartanAirV2 are less covisible than the 80\%-covisibility training distribution on ScanNet++V2.
The covisibility check counts a novel-view pixel as covisible only if its back-projected 3D point matches a point observed in an input view \emph{with valid ground-truth depth}, so ETH3D's sparse LiDAR depth (${\sim}20\%$ of pixels labeled) forces the sampling threshold down from 80\% to 18\% (following MapAnything~\cite{keetha2025mapanything}). Additionally, TartanAirV2's sparsely distributed views require relaxing it to 70\%.
The threshold is only a lower bound, and sampling against a sparse covisibility estimate is noisy, so the selected novel views can be far less covisible than anything \coolname sees during training (\cref{fig:covisibility_datasets}).
On ETH3D this pushes evaluation into a near-hallucination regime where all methods degrade; \coolname still places the most non-covisible pixels within the strict $\threshI$ threshold. Evaluating at such low covisibility also means that the Gaussians \coolname predicts to cover non-covisible regions can occlude covisible regions, thereby degrading the metrics, even on covisible pixels (\eg TartanAirV2 inlier rate of 27.6\% vs.\ 35.0\% for MapAnything).

\section{Ablation: What to Unfreeze}
\label{sec:ablation}

\begin{table}[t]
\caption{\label{tab:ablation}%
  \textbf{Ablation: which part of the model should we unfreeze during training.}
  We report average $\absrel\downarrow$ across ETH3D, ScanNet++V2, and TartanAirV2
  aggregated over both input views and novel views, computed using scale alignment.
}
\centering
\scriptsize
\setlength\tabcolsep{4pt}
\begin{tabular}{lcc}
\toprule
  \textbf{Method}
  & $\absrel\downarrow$
  & $\threshI\,\%\uparrow$ \\
\midrule
\coolname: all heads unfrozen (\textit{Ours})                        & \textbf{0.12}           & \textbf{43.6}           \\
\coolname: $+$ unfreeze multi-view transformer                  & 0.15           & 31.7           \\
\coolname: $+$ unfreeze multi-view transformer \& encoder              & 0.17           & 28.5           \\
\bottomrule
\end{tabular}
\end{table}

\cref{tab:ablation} ablates which components of the model to unfreeze during training.
The default \coolname configuration, all prediction heads unfrozen and the backbone frozen, achieves $\absrel = 0.12$ and $\threshI = 43.6\%$.
Unfreezing the multi-view transformer degrades $\absrel$ to $0.15$ and $\threshI$ to $31.7\%$, indicating that fine-tuning disrupts the pretrained multi-view attention representations.
Further unfreezing the encoder compounds the degradation ($\absrel = 0.17$, $\threshI = 28.5\%$).
These results confirm that the frozen backbone provides a strong geometric prior: the Gaussian head learns to reparameterize the backbone's point predictions into a volumetric representation without modifying the underlying feature extraction.
This finding reinforces the paper's central claim, that the 2.5D limitation is a property of the supervision signal rather than the network architecture.
We note that our scope here is a deliberately lightweight lift; unfreezing the backbone at substantially larger training scale remains an interesting question we do not address.

\section{Additional Qualitative Results}
\label{sec:qualitative_suppl}

\subsection{TartanAirV2 Results}
\label{sec:tartanair_qualitative}

\begin{figure*}[t]
\centering
\includegraphics[width=0.85\linewidth]{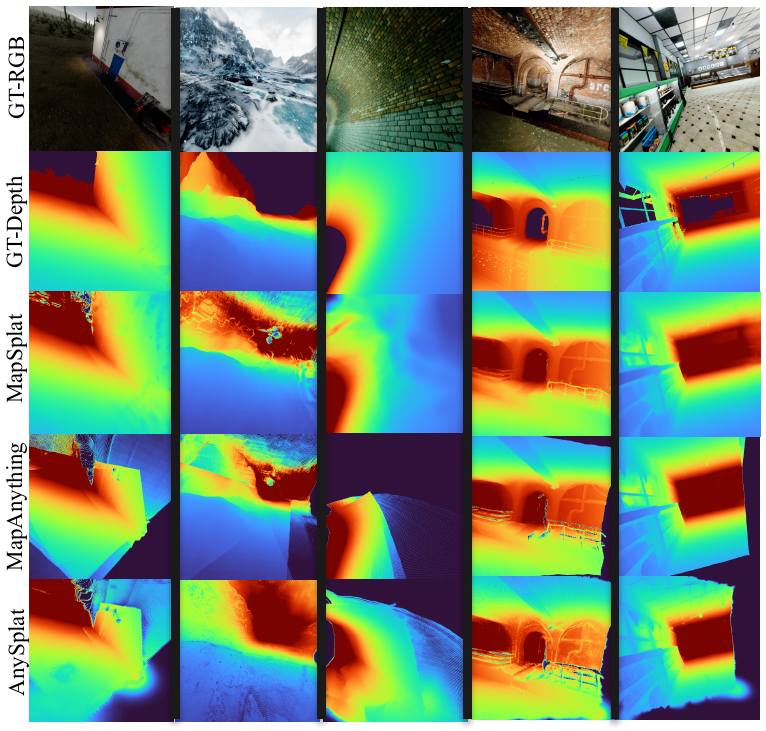}
\caption{\label{fig:tartanair_qualitative}%
\textbf{Qualitative results on TartanAirV2.}
\coolname generalizes zero-shot to synthetic scenes with diverse geometry and large depth ranges.
Each column is a held-out novel view from a different scene; rows show the RGB image, the ground-truth depth, and predictions from \coolname, MapAnything, and AnySplat.
\coolname recovers coherent geometry at occluded and inter-view regions where the 2.5D baselines leave holes, while maintaining accuracy on directly observable surfaces.
}
\end{figure*}

\cref{fig:tartanair_qualitative} shows qualitative results on TartanAirV2 across synthetic scenes spanning outdoor terrain, tunnels, and industrial interiors.
\coolname's rendered depth stays close to the ground truth across the large depth ranges of these scenes, while MapAnything leaves holes (dark regions) at geometry the input views do not observe and AnySplat's depth deviates visibly from the ground truth in several scenes.

\subsection{ETH3D Results}
\label{sec:eth3d_qualitative}

\begin{figure*}[t]
\centering
\includegraphics[width=0.85\linewidth]{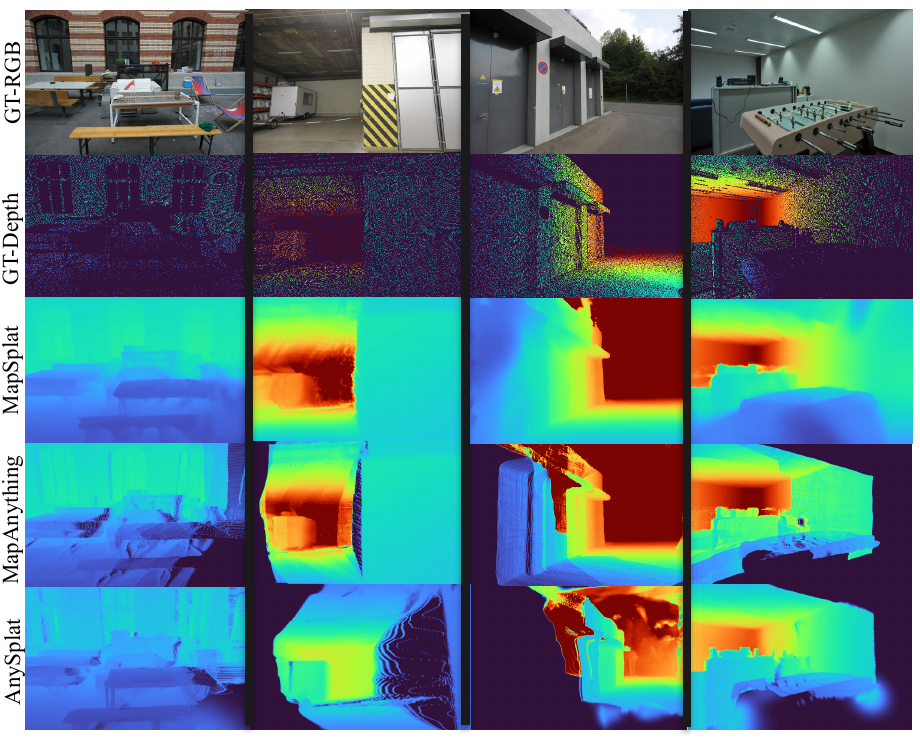}
\caption{\label{fig:eth3d_qualitative}%
\textbf{Qualitative results on ETH3D.}
Outdoor scenes with low input-to-novel-view covisibility are the primary challenge when benchmarking \coolname.
Each column is a held-out novel view from a different scene; rows show the RGB image, the ground-truth depth, and predictions from \coolname, MapAnything, and AnySplat.
Note how sparse the ground-truth LiDAR depth is, which is what forces the reduced covisibility threshold discussed in \cref{sec:eth3d_analysis}.
\coolname avoids the holes that afflict MapAnything and AnySplat, but where covisibility is lowest it must extrapolate from limited context, and the predicted depth in non-covisible regions can be inaccurate.
}
\end{figure*}

\cref{fig:eth3d_qualitative} shows qualitative results on ETH3D.
As discussed in \cref{sec:eth3d_analysis}, the sampled ETH3D novel views share little covisibility with the inputs, so the model must extrapolate geometry from limited context.
Despite this, \coolname produces dense, plausible depth maps at novel views, including in regions where the sparse LiDAR ground truth is empty, while MapAnything and AnySplat show large mispredicted or missing regions.
Errors concentrate at the least-covisible regions, where extrapolated depth can deviate substantially from the ground truth, consistent with the elevated ETH3D errors in \cref{tab:covis_split}.

\end{document}